\documentclass[10pt,twocolumn,letterpaper]{article}
\usepackage[T1]{fontenc}
\usepackage[pagenumbers]{cvpr}

\usepackage{cuted} 

\usepackage{currfile} 

\usepackage{caption} 

\usepackage{booktabs}
\usepackage{placeins}
\usepackage{multirow}
\usepackage{array}
\usepackage[normalem]{ulem}
\usepackage{tikz}
\usetikzlibrary{arrows.meta,positioning,fit,calc,shapes.misc}
\usepackage{amsmath,amssymb,amsthm}
\usepackage{colortbl}
\usepackage{tabularx}
\definecolor{TableGroup}{HTML}{F2F1EE}
\definecolor{TableOurs}{HTML}{EAF2EC}
\definecolor{TableMuted}{HTML}{626861}
\definecolor{TableAccent}{HTML}{355447}
\newcommand{\tablesd}[1]{\,{\text{\color{TableMuted}\fontsize{7}{8}\selectfont$\pm\,#1$}}}

\definecolor{accent}{HTML}{35655B}
\definecolor{pale}{HTML}{EFF5F2}
\newtheorem{proposition}{Proposition}
\newtheorem{corollary}{Corollary}
\usepackage{xspace}
\newcommand{\method}{MR-World\xspace}

\newcommand{\R}{\mathbb R}
\newcommand{\KL}{\operatorname{KL}}
\newcommand{\Ber}{\operatorname{Ber}}
\newcommand{\argmin}{\operatorname*{arg\,min}}
\definecolor{cvprblue}{rgb}{0.21,0.49,0.74}
\usepackage[pagebackref,breaklinks,colorlinks,allcolors=cvprblue]{hyperref}

\def\confName{CVPR}
\def\confYear{2027}

\title{MR-World: An Evidence Dynamics World Model for Active Multi-Task MRI Understanding}

\author{
Zhenxuan Zhang$^{1}$, Anbang Wang$^{1,5}$, Chenyu Zhang$^{1}$, Liwei Hu$^{1}$, Ruicheng Yuan$^{1}$,\\
Lei Zhu$^{6}$, Zi Wang$^{1}$, Peter J. Lally$^{1}$, Guang Yang$^{1,2,3,4}$\\[3pt]
{\small $^{1}$Department of Bioengineering and Imperial-X, Imperial College London, London, UK}\\[-1pt]
{\small $^{2}$National Heart and Lung Institute, Imperial College London, London SW7 2AZ, UK}\\[-1pt]
{\small $^{3}$Cardiovascular Research Centre, Royal Brompton Hospital, London SW3 6NP, UK}\\[-1pt]
{\small $^{4}$School of Biomedical Engineering \& Imaging Sciences, King's College London, London WC2R 2LS, UK}\\[-1pt]
{\small $^{5}$Sun Yat-sen University, Guangzhou, China}\\[-1pt]
{\small $^{6}$ROAS Thrust, The Hong Kong University of Science and Technology (Guangzhou), Guangzhou, China}\\[2pt]
{\tt\footnotesize \{zz2524, w.anbang25, chenyu.zhang24, l.hu25, r.yuan25, zi.wang, p.lally, g.yang\}@imperial.ac.uk}\\[-2pt]
{\tt\footnotesize leizhu@hkust-gz.edu.cn}\\[-6pt]
}

\begin{document}
\maketitle
\begin{abstract}
Clinical brain MRI relies on complementary contrasts for tumor delineation, disease recognition and reporting. Acquiring additional contrasts extends examination time, creating a need to improve interpretation from partial scans and select further acquisitions according to task needs. The central technical challenge is to preserve diagnostic information from observed images while predicting the benefit of an unseen contrast. We introduce \method, an evidence dynamics world model that learns how diagnostic evidence changes across acquisitions over fixed anatomy. Shared-subset supervision assigns different acquisition paths a common observed target when they reach the same contrast subset. Chained action-conditioned prediction learns evidence updates through imagined intermediate states. Task adapters decode observed Belief for segmentation, classification and reporting. Task values rank predicted updates, and each acquired image re-grounds the state. A conditional regret bound separates state-prediction error from task-score error. \method leads the compared segmentors in three-contrast mean Dice ($0.915$) and trained report generators in two-/four-contrast keyword macro-F1 ($0.112/0.108$). Its policies lead internal/external budget-average Dice ($0.892/0.681$). On MR-RATE development data, Belief increases fixed-path classification macro-F1 from $0.1610$ to $0.1655$, and one-step dynamics reduces weighted-BCE regret by $17.6\%$ under a common readout. These results demonstrate the complementary value of learned Belief representations for downstream interpretation and predicted evidence updates for acquisition.
\end{abstract}

\section{Introduction}
\label{sec:intro}
Brain MRI combines complementary contrasts for tumor delineation, disease recognition and radiology reporting. T1, T2, FLAIR and post-contrast T1 (T1ce) provide different views of the same anatomy, and clinical interpretation integrates evidence across them. Each additional contrast consumes scanner time, and patient tolerance and workflow constraints can limit the examination. This leads to two connected clinical needs: improving downstream predictions from a partial protocol, and identifying which additional contrast would provide useful evidence for the current task. Both depend on the learned representation, which determines how effectively the model uses the acquired images and how reliably it estimates the benefit of another acquisition. Therefore, learning the relationships between partial observations offers a common route to stronger MRI interpretation and task-aware acquisition.

\begin{figure*}[t]
\centering
\includegraphics[width=\textwidth]{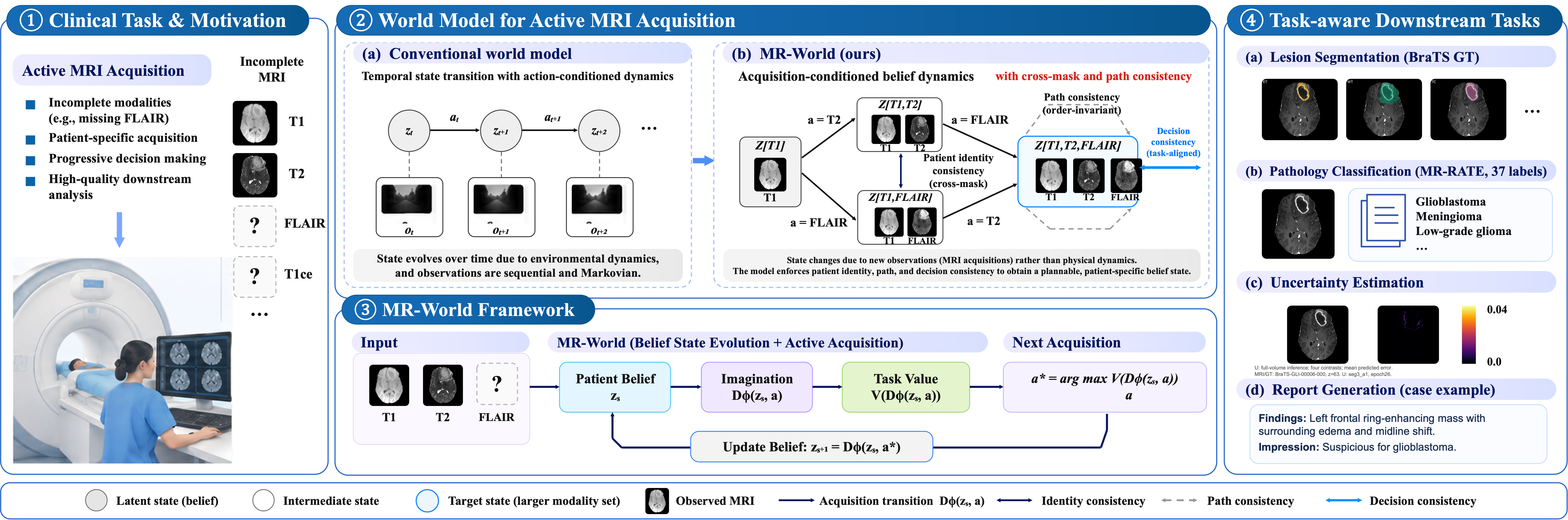}
\caption{\textbf{Task-aware MRI acquisition schematic.} Predicted Belief states score unseen contrasts; each selected real image updates the state. Task read-outs support segmentation, classification and reporting. Utilities and reports illustrate the interfaces.}
\label{fig:overview}
\end{figure*}

The challenge is to learn features that capture both the current examination and the information supplied by another contrast. Segmentation needs local boundaries, while disease recognition and reporting require broader anatomical and pathological context. The value of a contrast therefore depends on the observed images and the task. Current task predictions alone do not specify how unseen evidence will update the representation. A model must retain spatial detail, integrate complementary evidence and predict how an additional measurement changes it.

Existing methods provide important components of this capability. Missing-modality models improve segmentation from incomplete MRI inputs~\cite{ding2021rfnet,zhang2022mmformer,liu2023m3ae,wang2023shaspec}, but their task predictions do not directly specify how unseen evidence will update the current representation. Active feature acquisition learns measurement policies and task values, including with generative surrogates~\cite{shim2018jafa,li2021gsmrl,gadgil2024dime}. Applying these ideas to MRI requires a state that supports both detailed image interpretation and action-conditioned evidence prediction. Latent world models provide a route to planning through predicted states~\cite{hafner2020dreamer,hansen2024tdmpc2}. Existing MRI world models study enhancement kinetics and treatment-related evolution~\cite{kong2026cekworld,wang2026brainwm,zhao2026corewm}. Our problem concerns diagnostic evidence that changes as contrasts arrive within the same examination.

Our key insight is that evidence dynamics can serve as a representation-learning signal as well as a planning model. Contrast acquisition defines transitions over fixed anatomy. Different paths that reach the same acquired subset share an encoded observation target. Learning these transitions links partial observations through the evidence they reveal. The resulting Belief organizes current evidence for downstream task adapters and supplies a state for predicting future evidence. Belief therefore serves two purposes: task inference from observed images and acquisition planning through imagined updates. We call this formulation \emph{acquisition-indexed evidence dynamics}.

We introduce \method, a unified framework for Belief evidence dynamics (\cref{fig:overview}). Four Belief tokens organize anatomical, lesion, semantic and uncertainty cues. Shared-subset prediction links features across acquired subsets, while task supervision connects Belief to diagnostic outputs. Modular task adapters translate this learned evidence into tumor masks, pathology predictions and reports. Segmentation uses Belief-conditioned FiLM, classification uses disease-gated attention, and reporting uses token resampling. The same Belief interface also supports action-conditioned rollouts and task-value scoring. Each selected acquisition refreshes observed Belief through one encoder forward. These adapters deliver downstream task gains, while predicted updates guide further acquisition.

Our contributions are as follows:
\begin{itemize}
\setlength{\itemsep}{2pt}
\setlength{\parskip}{0pt}
\item We formulate within-examination MRI as learning evidence dynamics over acquired contrast subsets. Shared observation targets train features across partial inputs and ground predictions of future diagnostic evidence.
\item We develop a Belief interface that couples action-conditioned learning with modular task adapters. Belief-conditioned FiLM, disease-gated attention and token resampling support segmentation, pathology classification and report generation.
\item We derive a conditional decision-regret bound that separates state-prediction error from task-score error. Matched MR-RATE development controls separate representation and dynamics contributions.
\item We demonstrate downstream and acquisition benefits on BraTS-GLI, external BraTS-MEN and MR-RATE. With these task adapters, it leads the compared segmentors in mean Dice ($0.869/0.915$ at two/three contrasts) and trained report generators in keyword macro-F1 ($0.112/0.108$ at two/four contrasts).
\end{itemize}

Source code will be made public upon publication.

\section{Related Work}
\label{sec:related}
\paragraph{MRI inference and active acquisition.}
RFNet~\cite{ding2021rfnet}, mmFormer~\cite{zhang2022mmformer}, M$^3$AE~\cite{liu2023m3ae} and ShaSpec~\cite{wang2023shaspec} support segmentation when contrasts are missing. Their partial-input predictions provide a foundation for inference during an incomplete examination. Active MRI methods select k-space samples~\cite{pineda2020active,bakker2020experimental}, clinical modalities~\cite{bernardino2022rl} and cohort-level acquisitions~\cite{rheude2025cama}. MR-World studies the next contrast in a partial 3D examination. It combines observed task evidence with a prediction of the evidence that acquisition will supply.

\paragraph{Active feature acquisition.}
AFA selects measurements under a budget through learned policies~\cite{shim2018jafa}, information criteria~\cite{ma2019eddi} and generative surrogates~\cite{li2021gsmrl}. Direct valuation~\cite{covert2023dynamic,gadgil2024dime} and acquisition-conditioned neighbours~\cite{valancius2024aco} offer further decision rules. Model-based acquisition is therefore an established approach. We adapt these mechanisms to a common observed-state interface. Strategies share the final task reader, patients and available actions. The comparison locates gains in acquisition decisions and evaluates predicted evidence transitions alongside direct task valuation.

\paragraph{World models and latent planning.}
Dreamer~\cite{hafner2020dreamer,hafner2023dreamerv3}, TD-MPC2~\cite{hansen2024tdmpc2} and DINO-WM~\cite{zhou2024dinowm} support planning through predicted latent states. JEPA~\cite{assran2023ijepa} guides feature prediction, while VICReg~\cite{bardes2022vicreg} regularizes representation statistics. MRI world models address enhancement kinetics~\cite{kong2026cekworld}, treatment and future-scan prediction~\cite{wang2026brainwm}, and treatment-conditioned responses~\cite{zhao2026corewm}. MR-World indexes transitions by contrast acquisition within a fixed-anatomy examination. Shared-subset targets supervise its evidence dynamics. The shared state interface connects task inference, predicted transitions and planning throughout the acquisition cycle. The finite action space supports exhaustive search of the learned planning score, followed by state re-grounding with each real image.

\section{Method}
\label{sec:method}
\begin{figure*}[t]
\centering
\includegraphics[width=\textwidth]{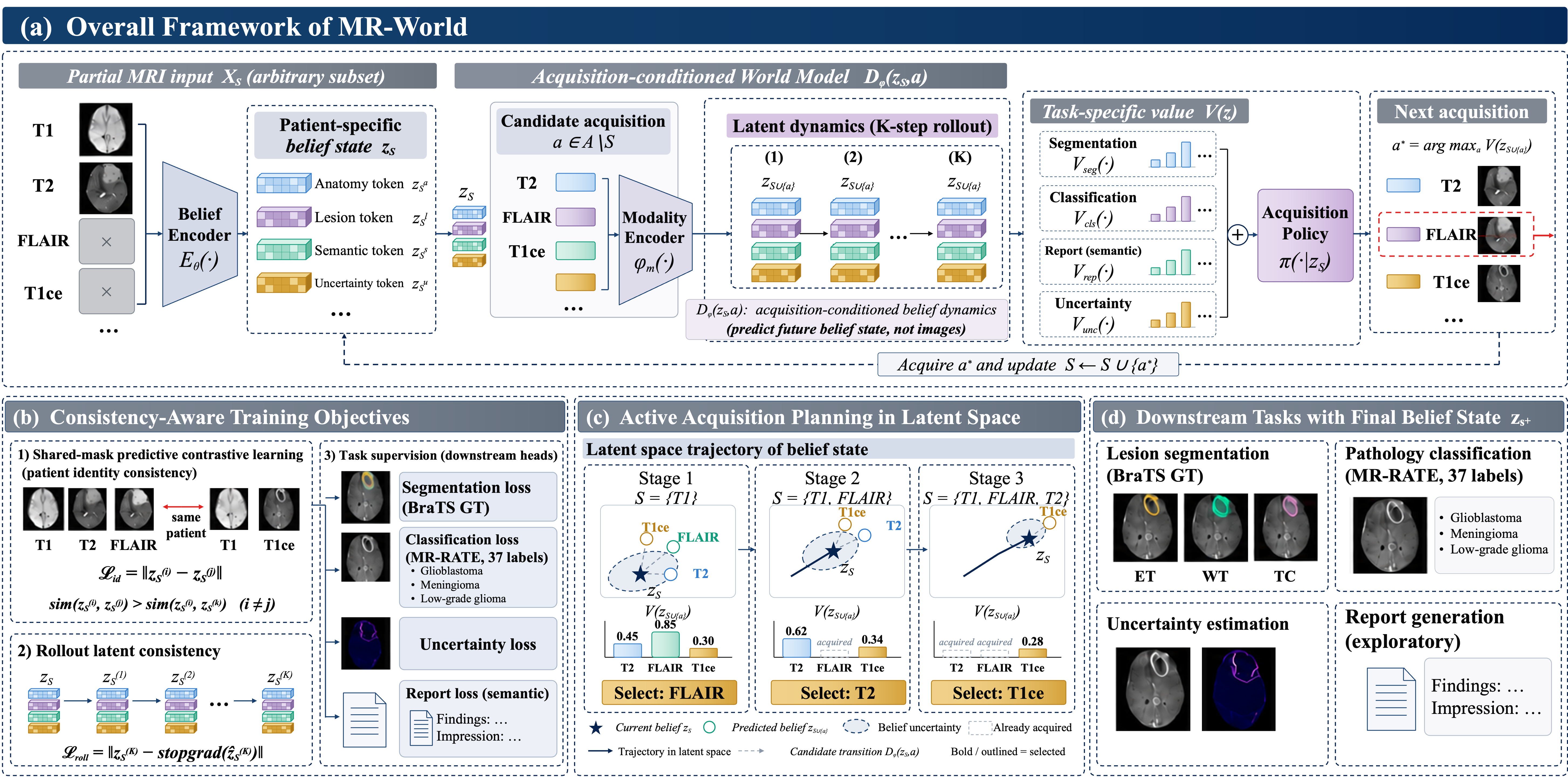}
\caption{\textbf{MR-World: from observed evidence to acquisition decisions.} A Belief state summarizes acquired MRI. Shared-mask training links observed and imagined states. The planner scores candidate acquisitions and updates the state after receiving the selected image. Task read-outs support segmentation, classification and reporting. Utilities are negative costs in \cref{eq:plan}; uncertainty and reports illustrate the interfaces.}
\label{fig:arch}
\end{figure*}

\subsection{Unified Belief interface}
A registered examination contains up to four contrasts: T1, T2, FLAIR and T1ce. The acquired mask $m_t\in\{0,1\}^4$ defines
\begin{equation}
o_t=(x\odot m_t,m_t),\qquad m_{t+1}=m_t+\mathbf e_{a_t},
\label{eq:obs}
\end{equation}
where $a_t\in\{i:m_{t,i}=0\}$ selects an available missing contrast. The policy starts from T1 and acquires two or three contrasts. The finite graph contains 15 nonempty subsets. Acquiring a contrast updates evidence about the same anatomy. Unacquired contrasts stay hidden until selected. Under a fixed encoder, observations reached through different histories share one encoded subset target. This grounds acquisition paths in measured evidence while retaining subset-dependent intermediate states.

The image encoder $E$ supplies visual tokens, and $P$ embeds the mask. Four learnable queries $S$ form the Belief state:
\begin{equation}
z_t=B\big(S;E(x\odot m_t),P(m_t)\big)\in\mathbb R^{4\times256}.
\label{eq:belief}
\end{equation}
Role-specific heads connect these tokens to anatomy, lesion, semantic and uncertainty supervision. MR-World separates evidence modeling from task decoding. Task $\tau$ reads the Belief interface as $\hat y_t^{(\tau)}=R_{\psi_\tau}(z_t,\mathcal F_t)$, where $\mathcal F_t$ supplies optional spatial encoder features. Segmentation uses lesion-Belief FiLM at four Swin-UNETR decoder stages~\cite{hatamizadeh2022swin}, with full-to-partial distillation for missing contrasts. Classification uses disease-gated attention over Belief and pooled mmFormer features~\cite{zhang2022mmformer}. Reporting resamples Belief into Qwen2.5-7B conditioning tokens~\cite{qwen2025qwen25}, with LoRA adapting the language decoder. These modules instantiate one evidence-to-output interface through backbone-specific visual encoders and task-fitted read-outs. The acquired mask, Belief construction, shared-subset targets and re-grounding rule define the common modeling formulation.

\subsection{Predicting and valuing acquisition}
An action-conditioned residual transformer predicts the state after contrast $a$:
\begin{equation}
\hat z_{t+1}=D_\phi(z_t,a)=z_t+f_\phi([z_t;e(a)]).
\label{eq:dyn}
\end{equation}
The model imagines future evidence before accessing candidate pixels. Its five-member ensemble supplies disagreement $\delta(z,a)$ through mean pairwise cosine distance. A task value scores each predicted state: segmentation uses gate uncertainty or supervised $1-\mathrm{Dice}$; classification predicts task-loss change. GLI Dice gains supervise D+V refitting for MEN transfer.

For a horizon $H$, the planner enumerates at most six feasible sequences under the evaluated budgets and executes the first action of
\begin{equation}
a^*_{1:H}=\arg\min_{a_{1:H}}\sum_{h=1}^H
\big[V(\hat z_{t+h})-\beta\delta(\hat z_{t+h-1},a_h)\big].
\label{eq:plan}
\end{equation}
The selected real image then re-grounds Belief with one encoder forward. Defaults are $H=1$ and $\beta=0$. This loop connects prediction, task valuation and observation. Exhaustive search is exact for the learned planning score on the finite action graph. Realized task costs then assess the quality of that score.

\subsection{Shared-subset learning}
\label{sec:plannable}
Each training batch shares a chain $m_0\subset m_1\subset m_2$. An EMA target encoder supplies $\bar z_{m_h}$ for each reached subset. With $\hat z_h=D_\phi(\hat z_{h-1},a_h)$ and $\hat z_0=z_0$,
\begin{equation}
\mathcal L_{\rm dyn}=\sum_{h=1}^{2}d_{\cos}(\hat z_h,\bar z_{m_h}),
\label{eq:rollout}
\end{equation}
where $d_{\cos}=1-\cos$ averages over tokens. Paths reaching the same subset share a target, and chained prediction trains on imagined intermediate states. The EMA encoder provides a slowly updated observed reference. The second transition consumes the first predicted state, matching the inputs encountered during an imagined rollout. Shared endpoint supervision links paths through their measured evidence, while the action embedding specifies each intermediate acquisition. InfoNCE $\ell$, a variance hinge and available task labels complete the objective:
\begin{equation}
\begin{aligned}
\mathcal L={}&\mathcal L_{\rm dyn}+\ell(z_0,z_2)+\mathcal L_{\rm var}+\mathcal L_{\rm sup}\\
&+\tfrac12\ell(D_\phi(z_0,a_1),\bar z_{m_1}).
\end{aligned}
\label{eq:pretrain}
\end{equation}
The shared chain aligns missingness across negatives. Observed and predictive terms link study identity with acquisition dynamics~\cite{hansen2024tdmpc2,assran2023ijepa,bardes2022vicreg}. Because every study follows the same chain within a batch, missingness alone cannot identify its positive pair. The variance hinge promotes variation across study representations. Task supervision attaches the available annotations to these states, and value fitting translates the representation into task-specific acquisition scores.

\subsection{Spatial--Belief adaptation}
\label{sec:joint_method}
Four encoder-grid pools retain $s_t\in\mathbb R^{4\times256}$. A spatial classifier gives hidden features $h_t$ and logits $\ell_t^s$. After spatial adaptation, its weights stay frozen. A disease-specific query uses $h_t$ to retrieve observed Belief evidence:
\begin{equation}
\begin{aligned}
c_{t,k}&=\operatorname{softmax}\!\left(\frac{q_k(h_t)K(z_t)^\top}{\sqrt{128}}\right)V_b(z_t),\\
\ell_{t,k}&=\ell_{t,k}^s+\sigma(g_k)r([h_t;c_{t,k}]).
\end{aligned}
\label{eq:gated_belief}
\end{equation}
Each disease has its own attention over the four Belief tokens. The spatial feature conditions this retrieval, so the residual adds case-specific context to the existing local evidence. Zero initialization preserves the original spatial logits. The spatial branch remains fixed as the residual learns an additional route from Belief to each disease score. The augmented function class therefore retains the spatial source. BCE fits the added branch, and distillation regularizes its changes relative to source predictions. Held-out comparisons measure the resulting task benefit. Training patients fit label thresholds; validation selects the residual scale.

\begin{figure*}[!t]
\begin{minipage}[t]{\columnwidth}
\vspace{0pt}
\centering
\includegraphics[width=\columnwidth]{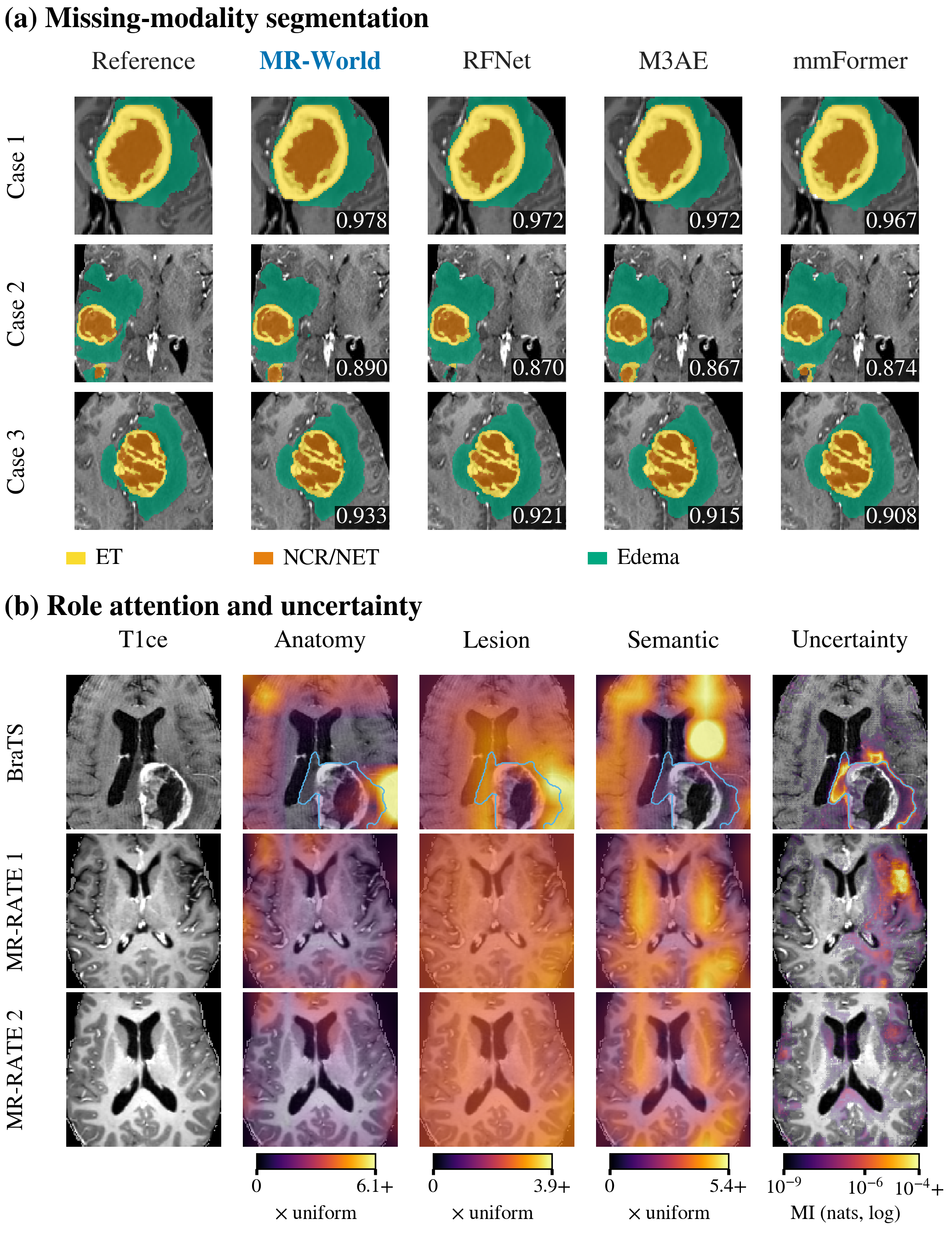}
\caption{\textbf{Segmentation and Belief responses.} T1+T1ce. (a) Equal-input segmentation ROIs; corners show volume Dice. (b) Role attention and WT epistemic MI from 20 posterior samples on BraTS-GLI and MR-RATE development examples. Cyan marks reference WT; each response type uses its specified scale.}
\label{fig:downstream}
\end{minipage}\hfill
\begin{minipage}[t]{\columnwidth}
\vspace{0pt}
\centering
\includegraphics[width=\columnwidth]{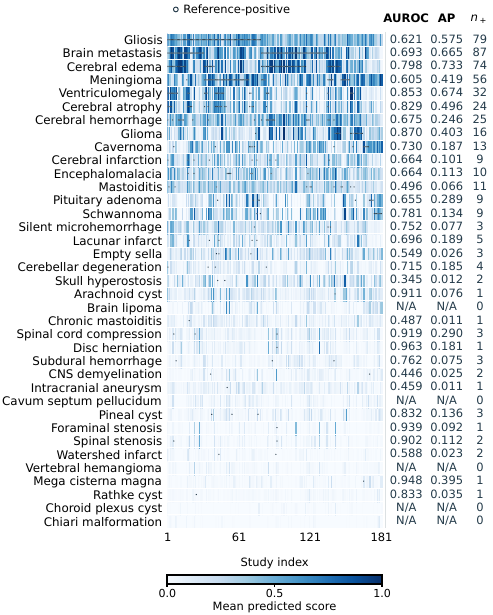}
\caption{\textbf{Classification across 37 labels on MR-RATE.} Three-fit mean scores on the development cohort; circles mark reference positives. Right: per-fit mean AUROC/AP and positive counts. Training support orders rows; reference labels order studies. N/A denotes no positives.}
\label{fig:classification_performance}
\end{minipage}
\end{figure*}

For classification planning, spatial context augments Belief as $u_t=[s_t;z_t]\in\mathbb R^{8\times256}$. The residual transformer predicts this augmented state under the same acquired-subset transition formulation. Real training transitions supervise normalized successor states and task logits. The joint dynamics combine normalized smooth-$\ell_1$ state error, successor-logit KL with weight 0.5, and weighted BCE with weight 0.1. Dynamics and gain fitting each use 2,000 updates, batch size 64 and learning rate $10^{-4}$. Gain fitting takes imagined successors as inputs and realized training-cost changes as targets. This matches the state distribution used to score actions at deployment, while the acquired successor supplies the observed reference for supervision. The gain network reads the current state, imagined successor, mask and action, and predicts weighted-BCE change under the spatial task head. These acquisition modules freeze before final disease-gated read-out fitting. All policies then share that final reader and thresholds. State tables cache each study/subset once. Selection reveals its observed successor; online use obtains that update with one encoder forward.

\paragraph{Adaptivity headroom.}
\label{sec:voa}
For a fixed representation, budget and per-case utility $g_c$, adaptivity offers the oracle-to-fixed gap $\mathbb E_c[\max_s g_c(s)]-\max_s\mathbb E_c[g_c(s)]$. Enumerating the subset graph makes this headroom computable alongside the learned policy's realized gain.

\paragraph{Decision stability.}
\label{sec:decision_analysis}
Fix one study and its current state $v$. Let $v_a$ be the encoded successor and $c_a$ its realized task cost. The state $v$ can be Belief $z_t$ or the joint state $u_t$. The fixed score $q_v(w,a)$ evaluates a successor $w$ for the current state and candidate action. The same task read-out defines every compared cost. Suppose $\|D(v,a)-v_a\|\le\epsilon$, the fixed score $q_v(\cdot,a)$ is $M$-Lipschitz, and $|q_v(v_a,a)-c_a|\le\eta$ for every feasible action~\cite{asadi2018lipschitz}.
\begin{proposition}[Decision stability]
\label{prop:decision_stability}
For $H=1$, $\beta=0$ and $\hat a\in\arg\min_a q_v(D(v,a),a)$,
\begin{equation}
0\le c_{\hat a}-\min_a c_a\le2(\eta+M\epsilon).
\label{eq:decision_regret}
\end{equation}
\end{proposition}
The bound connects state fidelity with task-score accuracy. The term $M\epsilon$ measures how state-prediction error propagates through the read-out; $\eta$ captures score error on the observed successor, including a reader mismatch. Separate state and task-value supervision address these two terms. A unique best action is preserved when its cost gap exceeds $2(\eta+M\epsilon)$. Each predicted cost differs from its realized cost by at most $\eta+M\epsilon$. Since $\hat a$ minimizes predicted cost, applying this error bound to $\hat a$ and a true minimizer gives the factor of two.

\section{Experiments}
\label{sec:exp}
\begin{table*}[!t]
\centering\footnotesize
\caption{\textbf{Acquisition policies on BraTS-GLI and BraTS-MEN.} ET/WT/TC Dice after $n$ contrasts from T1; mean $\pm$ study SD after averaging available runs per study. Avg. averages the two- and three-contrast Dice within each study. All policies share the segmentor within each cohort. Bold/underline mark best/second-best means; ties share a rank.}
\label{tab:acquisition_cohorts}\label{tab:brats}\label{tab:men}
\setlength{\tabcolsep}{3pt}\renewcommand{\arraystretch}{1.08}
\begin{tabularx}{\textwidth}{@{}>{\raggedright\arraybackslash}Xcccccc@{}}
\toprule
\multirow{3}{*}{Method} & \multicolumn{3}{c}{\textbf{\textcolor{TableAccent}{Internal evaluation}}} & \multicolumn{3}{c}{\textbf{\textcolor{TableAccent}{External evaluation}}} \\
& \multicolumn{3}{c}{BraTS-GLI} & \multicolumn{3}{c}{BraTS-MEN} \\
\cmidrule(lr){2-4}\cmidrule(l){5-7}
& Dice $n=2\uparrow$ & Dice $n=3\uparrow$ & Avg. Dice $\uparrow$ & Dice $n=2\uparrow$ & Dice $n=3\uparrow$ & Avg. Dice $\uparrow$ \\
\midrule
Random & $0.785\tablesd{0.156}$ & $0.862\tablesd{0.123}$ & $0.824\tablesd{0.138}$ & $0.469\tablesd{0.332}$ & $0.588\tablesd{0.352}$ & $0.529\tablesd{0.332}$  \\
Gate-oracle & $0.797\tablesd{0.179}$ & $0.882\tablesd{0.144}$ & $0.840\tablesd{0.157}$ & $0.563\tablesd{0.426}$ & $0.631\tablesd{0.420}$ & $0.597\tablesd{0.410}$  \\
Ensemble disagreement & $0.754\tablesd{0.190}$ & $0.830\tablesd{0.172}$ & $0.792\tablesd{0.175}$ & $0.388\tablesd{0.368}$ & $0.497\tablesd{0.404}$ & $0.443\tablesd{0.368}$  \\
JAFA-style RL~\cite{shim2018jafa} & $\mathbf{0.869}\tablesd{0.133}$ & $0.898\tablesd{0.114}$ & $0.884\tablesd{0.123}$ & $0.454\tablesd{0.398}$ & $0.694\tablesd{0.384}$ & $0.574\tablesd{0.357}$  \\
GSMRL-style~\cite{li2021gsmrl} & $\mathbf{0.869}\tablesd{0.133}$ & $\underline{0.911}\tablesd{0.106}$ & $\underline{0.890}\tablesd{0.118}$ & $\underline{0.664}\tablesd{0.388}$ & $\underline{0.696}\tablesd{0.385}$ & $\underline{0.680}\tablesd{0.378}$  \\
Gain regression~\cite{gadgil2024dime} & $\underline{0.867}\tablesd{0.132}$ & $0.898\tablesd{0.121}$ & $0.882\tablesd{0.126}$ & $0.568\tablesd{0.415}$ & $\underline{0.696}\tablesd{0.385}$ & $0.632\tablesd{0.376}$  \\
\midrule
\rowcolor{TableOurs}\textbf{MR-World} & $\mathbf{0.869}\tablesd{0.133}$ & $\mathbf{0.915}\tablesd{0.115}$ & $\mathbf{0.892}\tablesd{0.120}$ & $\mathbf{0.665}\tablesd{0.388}$ & $\mathbf{0.697}\tablesd{0.384}$ & $\mathbf{0.681}\tablesd{0.377}$  \\
\bottomrule
\end{tabularx}
\end{table*}

\begin{table*}[!t]
\centering\footnotesize
\caption{\textbf{Tumor segmentation on BraTS-GLI.} Mean $\pm$ between-study SD. Two contrasts: T1+T1ce; three contrasts: T1+T1ce+FLAIR. ET: enhancing tumor; WT: whole tumor; TC: tumor core. All methods use the same cases and observed contrasts. Bold/underline mark best/second-best means.}
\label{tab:seg_readout}
\setlength{\tabcolsep}{2.5pt}\renewcommand{\arraystretch}{1.08}
\begin{tabularx}{\textwidth}{@{}>{\raggedright\arraybackslash}Xcccccccc@{}}
\toprule
Method & \multicolumn{4}{c}{\textbf{Two contrasts}} & \multicolumn{4}{c}{\textbf{Three contrasts}} \\
\cmidrule(lr){2-5}\cmidrule(l){6-9}
& ET $\uparrow$ & WT $\uparrow$ & TC $\uparrow$ & Mean $\uparrow$ & ET $\uparrow$ & WT $\uparrow$ & TC $\uparrow$ & Mean $\uparrow$ \\
\midrule
RFNet & $0.844\tablesd{0.231}$ & $\underline{0.824}\tablesd{0.136}$ & $\mathbf{0.901}\tablesd{0.179}$ & $\underline{0.856}\tablesd{0.161}$ & $\underline{0.869}\tablesd{0.186}$ & $\underline{0.929}\tablesd{0.066}$ & $\mathbf{0.919}\tablesd{0.125}$ & $\underline{0.906}\tablesd{0.107}$ \\
mmFormer & $0.834\tablesd{0.227}$ & $0.801\tablesd{0.135}$ & $0.865\tablesd{0.202}$ & $0.833\tablesd{0.164}$ & $0.850\tablesd{0.190}$ & $0.912\tablesd{0.091}$ & $0.894\tablesd{0.162}$ & $0.886\tablesd{0.126}$ \\
M3AE & $\underline{0.847}\tablesd{0.217}$ & $0.803\tablesd{0.176}$ & $\underline{0.899}\tablesd{0.175}$ & $0.850\tablesd{0.168}$ & $0.861\tablesd{0.191}$ & $0.924\tablesd{0.075}$ & $\underline{0.912}\tablesd{0.126}$ & $0.899\tablesd{0.111}$ \\
\midrule
\rowcolor{TableOurs}\textbf{MR-World} & $\mathbf{0.866}\tablesd{0.202}$ & $\mathbf{0.842}\tablesd{0.118}$ & $0.898\tablesd{0.168}$ & $\mathbf{0.869}\tablesd{0.133}$ & $\mathbf{0.893}\tablesd{0.147}$ & $\mathbf{0.943}\tablesd{0.061}$ & $0.910\tablesd{0.148}$ & $\mathbf{0.915}\tablesd{0.115}$ \\
\bottomrule
\end{tabularx}
\end{table*}

\begin{table*}[!t]
\begin{minipage}[t]{\columnwidth}
\vspace{0pt}
\centering\footnotesize
\caption{\textbf{MR-RATE classification with three acquired contrasts.} Mean $\pm$ seed SD over three fits. T1-start policies share the spatial--Belief classifier and training-fitted thresholds (\cref{sec:exp_protocol}). Bold/underline: best/second-best mean.}
\label{tab:mrrate_joint}
\setlength{\tabcolsep}{1.6pt}\renewcommand{\arraystretch}{1.08}
\begin{tabularx}{\columnwidth}{@{}>{\raggedright\arraybackslash}Xccc@{}}
\toprule
Method & Macro-F1 $\uparrow$ & AUROC $\uparrow$ & mAP $\uparrow$ \\
\midrule
Random & $0.1486\tablesd{0.0048}$ & $0.7072\tablesd{0.0062}$ & $0.1983\tablesd{0.0062}$  \\
\mbox{Ensemble disag.} & $0.1486\tablesd{0.0092}$ & $0.6950\tablesd{0.0034}$ & $0.2066\tablesd{0.0062}$  \\
Gain regression & $\underline{0.1598}\tablesd{0.0118}$ & $0.7137\tablesd{0.0055}$ & $0.2242\tablesd{0.0139}$  \\
JAFA-style RL & $0.1540\tablesd{0.0072}$ & $\mathbf{0.7164}\tablesd{0.0158}$ & $0.2205\tablesd{0.0147}$  \\
GSMRL-style & $0.1561\tablesd{0.0045}$ & $\underline{0.7147}\tablesd{0.0085}$ & $\underline{0.2258}\tablesd{0.0231}$  \\
Imitation policy & $0.1536\tablesd{0.0049}$ & $0.7067\tablesd{0.0130}$ & $0.2195\tablesd{0.0130}$  \\
\midrule
\rowcolor{TableOurs}\textbf{MR-World} & $\mathbf{0.1655}\tablesd{0.0166}$ & $0.7144\tablesd{0.0028}$ & $\mathbf{0.2263}\tablesd{0.0260}$  \\
\bottomrule
\end{tabularx}

\end{minipage}\hfill
\begin{minipage}[t]{\columnwidth}
\vspace{0pt}
\centering\footnotesize
\caption{\textbf{Dynamics ablation on MR-RATE.} Three-contrast validation; shared frozen spatial--Belief classifier and thresholds. Mean $\pm$ three-seed SD; bold/underline: best/second-best mean within each row.}
\label{tab:dynamics_ablation}
\setlength{\tabcolsep}{1.4pt}\renewcommand{\arraystretch}{1.12}
\begin{tabularx}{\columnwidth}{@{}>{\raggedright\arraybackslash}Xccc@{}}
\toprule
Metric & No dynamics & One step & Two steps \\
\midrule
Macro-F1 $\uparrow$ & $0.1622\tablesd{0.0084}$ & $\mathbf{0.1661}\tablesd{0.0126}$ & $\underline{0.1649}\tablesd{0.0138}$  \\
Micro-F1 $\uparrow$ & $0.4459\tablesd{0.0058}$ & $\mathbf{0.4550}\tablesd{0.0069}$ & $\underline{0.4526}\tablesd{0.0105}$  \\
AUROC $\uparrow$ & $0.7133\tablesd{0.0052}$ & $\mathbf{0.7195}\tablesd{0.0066}$ & $\underline{0.7178}\tablesd{0.0063}$  \\
mAP $\uparrow$ & $\underline{0.2209}\tablesd{0.0138}$ & $\underline{0.2209}\tablesd{0.0108}$ & $\mathbf{0.2327}\tablesd{0.0227}$  \\
BCE regret $\downarrow$ & $0.0970\tablesd{0.0127}$ & $\underline{0.0799}\tablesd{0.0141}$ & $\mathbf{0.0790}\tablesd{0.0113}$  \\
\bottomrule
\end{tabularx}

\end{minipage}
\end{table*}
\begin{table*}[!t]
\centering\footnotesize
\caption{\textbf{Report-generation comparison on MR-RATE.} Values are the fixed-checkpoint score $\pm$ patient-bootstrap SD (5,000 resamples). All scores and SDs are multiplied by 100 and shown to two decimals. The columns summarize label coverage, agreement and text overlap. All label scores use the same keyword extractor and report-derived targets. Jaccard averages label-set overlap per report. Bold/underline mark best/second-best means within each budget. Slices denotes five separate images per contrast. Size gives nominal checkpoint scale.}
\label{tab:report_comparison_main}
\setlength{\tabcolsep}{1.5pt}\renewcommand{\arraystretch}{1.14}
\begin{tabularx}{\textwidth}{@{}>{\raggedright\arraybackslash}Xcllrrrrrrr@{}}
\toprule
\multirow{2}{*}{Method} & \multirow{2}{*}{Size} & \multirow{2}{*}{Input} & \multirow{2}{*}{Trained} & \multicolumn{5}{c}{Report-label agreement $\uparrow$} & \multicolumn{2}{c}{Text similarity $\uparrow$} \\
\cmidrule(lr){5-9}\cmidrule(l){10-11}
 & & & & Macro-F1 & Micro-F1 & Bal.Acc. & MCC & Jaccard & BLEU-4 & ROUGE-L \\
\midrule
\rowcolor{TableGroup}\multicolumn{11}{@{}l}{\bfseries (a) Two contrasts: T1 + T1ce} \\
\addlinespace[2pt]
\rowcolor{TableGroup}\multicolumn{11}{@{}l}{\itshape Zero-shot models} \\
Qwen2.5-VL~\cite{bai2025qwen25vl} & 7B & slices & no & $4.32\tablesd{0.53}$ & $16.06\tablesd{1.67}$ & $50.34\tablesd{0.39}$ & $0.25\tablesd{0.67}$ & $10.52\tablesd{1.25}$ & $1.14\tablesd{0.09}$ & $14.25\tablesd{0.13}$  \\
InternVL3~\cite{zhu2025internvl3} & 8B & montage & no & $5.78\tablesd{0.52}$ & $22.25\tablesd{1.52}$ & $49.75\tablesd{0.39}$ & $-0.52\tablesd{0.59}$ & $14.57\tablesd{1.21}$ & $1.84\tablesd{0.10}$ & $15.02\tablesd{0.12}$  \\
\addlinespace[2pt]
\rowcolor{TableGroup}\multicolumn{11}{@{}l}{\itshape Fine-tuned models} \\
HuatuoGPT-Vision~\cite{chen2024huatuogptvision} & 7B & montage & yes & $\underline{8.49}\tablesd{0.79}$ & $37.02\tablesd{2.28}$ & $50.14\tablesd{0.50}$ & $\underline{1.20}\tablesd{0.83}$ & $26.35\tablesd{2.13}$ & $\underline{5.60}\tablesd{0.31}$ & $17.26\tablesd{0.27}$  \\
MAIRA-2~\cite{bannur2024maira2} & 7B & montage & yes & $5.85\tablesd{0.50}$ & $\underline{37.65}\tablesd{2.70}$ & $50.36\tablesd{0.39}$ & $0.58\tablesd{0.74}$ & $30.13\tablesd{2.62}$ & $4.11\tablesd{0.28}$ & $18.16\tablesd{0.38}$  \\
CheXagent~\cite{chen2024chexagent} & 8B & montage & yes & $4.57\tablesd{0.38}$ & $36.26\tablesd{3.25}$ & $50.10\tablesd{0.32}$ & $0.08\tablesd{0.38}$ & $29.65\tablesd{3.11}$ & $4.62\tablesd{0.28}$ & $18.49\tablesd{0.34}$  \\
LLaVA-Rad~\cite{zambranochaves2025llavarad} & 7B & montage & yes & $3.92\tablesd{0.44}$ & $24.65\tablesd{1.80}$ & $50.07\tablesd{0.31}$ & $-0.29\tablesd{0.57}$ & $16.58\tablesd{1.37}$ & $4.15\tablesd{0.34}$ & $18.52\tablesd{0.41}$  \\
Qwen2.5-VL & 7B & montage & yes & $5.58\tablesd{0.58}$ & $30.70\tablesd{2.40}$ & $\underline{50.54}\tablesd{0.41}$ & $1.15\tablesd{0.68}$ & $23.79\tablesd{2.49}$ & $5.35\tablesd{0.41}$ & $18.82\tablesd{0.30}$  \\
InternVL3 & 8B & montage & yes & $6.03\tablesd{0.52}$ & $36.60\tablesd{2.80}$ & $50.29\tablesd{0.32}$ & $1.03\tablesd{0.66}$ & $\underline{30.49}\tablesd{2.92}$ & $5.51\tablesd{0.27}$ & $\underline{19.18}\tablesd{0.32}$  \\
\cmidrule(lr){1-11}
\rowcolor{TableOurs}\textbf{MR-World} & 7B & belief & yes & $\mathbf{11.18}\tablesd{1.37}$ & $\mathbf{42.66}\tablesd{2.44}$ & $\mathbf{51.78}\tablesd{0.75}$ & $\mathbf{4.81}\tablesd{1.48}$ & $\mathbf{32.88}\tablesd{2.38}$ & $\mathbf{5.69}\tablesd{0.41}$ & $\mathbf{19.43}\tablesd{0.37}$  \\
\addlinespace[2pt]
\midrule
\rowcolor{TableGroup}\multicolumn{11}{@{}l}{\bfseries (b) Four contrasts: T1 + T1ce + FLAIR + T2} \\
\addlinespace[2pt]
\rowcolor{TableGroup}\multicolumn{11}{@{}l}{\itshape Zero-shot models} \\
Qwen2.5-VL & 7B & slices & no & $4.07\tablesd{1.05}$ & $10.85\tablesd{1.40}$ & $50.54\tablesd{0.80}$ & $0.22\tablesd{1.12}$ & $6.84\tablesd{1.20}$ & $1.20\tablesd{0.09}$ & $13.66\tablesd{0.13}$  \\
InternVL3~\cite{zhu2025internvl3} & 8B & montage & no & $4.36\tablesd{0.50}$ & $16.43\tablesd{1.42}$ & $49.99\tablesd{0.42}$ & $0.32\tablesd{0.69}$ & $10.06\tablesd{1.13}$ & $1.56\tablesd{0.13}$ & $15.64\tablesd{0.16}$  \\
\addlinespace[2pt]
\rowcolor{TableGroup}\multicolumn{11}{@{}l}{\itshape Fine-tuned models} \\
HuatuoGPT-Vision & 7B & montage & yes & $\underline{9.88}\tablesd{1.14}$ & $39.54\tablesd{2.09}$ & $\underline{51.09}\tablesd{0.70}$ & $\underline{2.85}\tablesd{1.30}$ & $29.53\tablesd{2.15}$ & $\underline{5.98}\tablesd{0.37}$ & $17.59\tablesd{0.28}$  \\
MAIRA-2 & 7B & montage & yes & $5.02\tablesd{0.39}$ & $\mathbf{46.48}\tablesd{3.59}$ & $50.04\tablesd{0.06}$ & $0.49\tablesd{0.53}$ & $\mathbf{39.84}\tablesd{3.64}$ & $3.68\tablesd{0.29}$ & $18.32\tablesd{0.46}$  \\
CheXagent & 8B & montage & yes & $5.24\tablesd{0.51}$ & $\underline{46.32}\tablesd{3.53}$ & $50.14\tablesd{0.17}$ & $0.53\tablesd{0.46}$ & $\underline{39.62}\tablesd{3.53}$ & $5.23\tablesd{0.30}$ & $\underline{20.14}\tablesd{0.52}$  \\
LLaVA-Rad & 7B & montage & yes & $3.78\tablesd{0.49}$ & $26.37\tablesd{2.22}$ & $50.06\tablesd{0.26}$ & $0.02\tablesd{0.74}$ & $18.58\tablesd{1.83}$ & $4.53\tablesd{0.36}$ & $19.24\tablesd{0.37}$  \\
Qwen2.5-VL & 7B & montage & yes & $6.68\tablesd{0.69}$ & $34.57\tablesd{2.28}$ & $51.03\tablesd{0.41}$ & $2.62\tablesd{0.84}$ & $26.62\tablesd{2.23}$ & $4.69\tablesd{0.33}$ & $18.37\tablesd{0.28}$  \\
InternVL3 & 8B & montage & yes & $6.64\tablesd{0.61}$ & $36.12\tablesd{2.93}$ & $50.85\tablesd{0.36}$ & $1.32\tablesd{0.67}$ & $28.75\tablesd{2.67}$ & $3.99\tablesd{0.26}$ & $17.93\tablesd{0.36}$  \\
\cmidrule(lr){1-11}
\rowcolor{TableOurs}\textbf{MR-World} & 7B & belief & yes & $\mathbf{10.82}\tablesd{1.20}$ & $40.77\tablesd{2.41}$ & $\mathbf{51.57}\tablesd{0.59}$ & $\mathbf{4.25}\tablesd{1.35}$ & $32.13\tablesd{2.43}$ & $\mathbf{6.03}\tablesd{0.43}$ & $\mathbf{20.21}\tablesd{0.38}$  \\
\bottomrule
\end{tabularx}
\end{table*}

\subsection{Evaluation protocol}
\label{sec:exp_protocol}
BraTS-GLI~\cite{baid2021brats} provides 35 test studies with ET/WT/TC masks; BraTS-MEN~\cite{labella2023men} provides 1,000 studies for frozen cross-disease transfer. MR-RATE~\cite{mrrate2025} supplies 37 report-derived labels and reports. Classification uses 4,698 training studies (2,624 patients) and 181 testing studies (116 patients). Training fits thresholds; validation selects each family's recipe by three-seed mean macro-F1. The official patient split supplies a separate frozen follow-up on all 274 studies (175 other patients), including four without T1ce. Reporting uses 270 complete studies (173 patients).

Acquisition starts from T1 at two/three-contrast budgets. Registered $128^3$ crops supply observed states. AFA baselines use common-state adaptations. Learned policies use current evidence; gate-oracle additionally inspects candidates. Strategies share classifiers, thresholds and available actions within seeds 11/22/33. Classification reports seed SD; paired intervals resample patients with all visits retained. Report SD uses common patient-bootstrap draws retaining all visits; segmentation SD describes studies after run averaging. Macro-F1 includes all 37 labels; AUROC/mAP use training-supported labels with both outcomes. The experiments examine two complementary contributions: observed Belief supports recognition, and predicted Belief supports acquisition.

\subsection{Cross-disease acquisition and segmentation}
With the frozen distilled Swin segmentor shared across policies, MR-World achieves competitive acquisition performance and leads three-contrast and budget-average Dice ($0.892$) on BraTS-GLI (\cref{tab:acquisition_cohorts}). GSMRL-style acquisition reaches $0.911$ at three contrasts and $0.890$ on average. On external BraTS-MEN, MR-World achieves the highest displayed means, $0.665/0.697$ at two/three contrasts and $0.681$ on average. GSMRL-style acquisition reaches $0.664/0.696$ and $0.680$. The BraTS-MEN row uses one fit; MEN labels are excluded from policy fitting.

The acquired contrasts are then read by the segmentor. Under the same observed inputs, the Belief-conditioned segmentor achieves the highest mean Dice, $0.869/0.915$ at two/three contrasts (\cref{tab:seg_readout}), compared with RFNet's $0.856/0.906$. MR-World leads enhancing-tumor and whole-tumor Dice at both budgets. At three contrasts, these scores reach $0.893$ and $0.943$, compared with RFNet's $0.869$ and $0.929$. \Cref{fig:downstream} shows segmentation ROIs, role attention and WT epistemic variation from 20 posterior samples.

\subsection{Belief improves recognition and acquisition}
\label{sec:exp_mrrate}
On matched acquisition paths, training-fitted thresholds raise spatial macro-F1 from $0.1528$ to $0.1610$. Adding disease-gated Belief raises macro-F1 to $0.1655$ with frozen spatial weights. AUROC increases from $0.7135$ to $0.7144$, and mAP increases from $0.2245$ to $0.2263$.

With the common final reader, MR-World achieves the highest mean macro-F1 ($0.1655$) and mAP ($0.2263$) among the compared acquisition pipelines (\cref{tab:mrrate_joint}). Gain regression reaches macro-F1 $0.1598$, and GSMRL-style RL reaches mAP $0.2258$. \Cref{fig:classification_performance} shows predicted scores and reference positives across all 37 labels. Glioma, ventriculomegaly and cerebral atrophy reach AUROC $0.870$, $0.853$ and $0.829$, respectively.

\begin{figure*}[!t]
\centering\includegraphics[width=\textwidth]{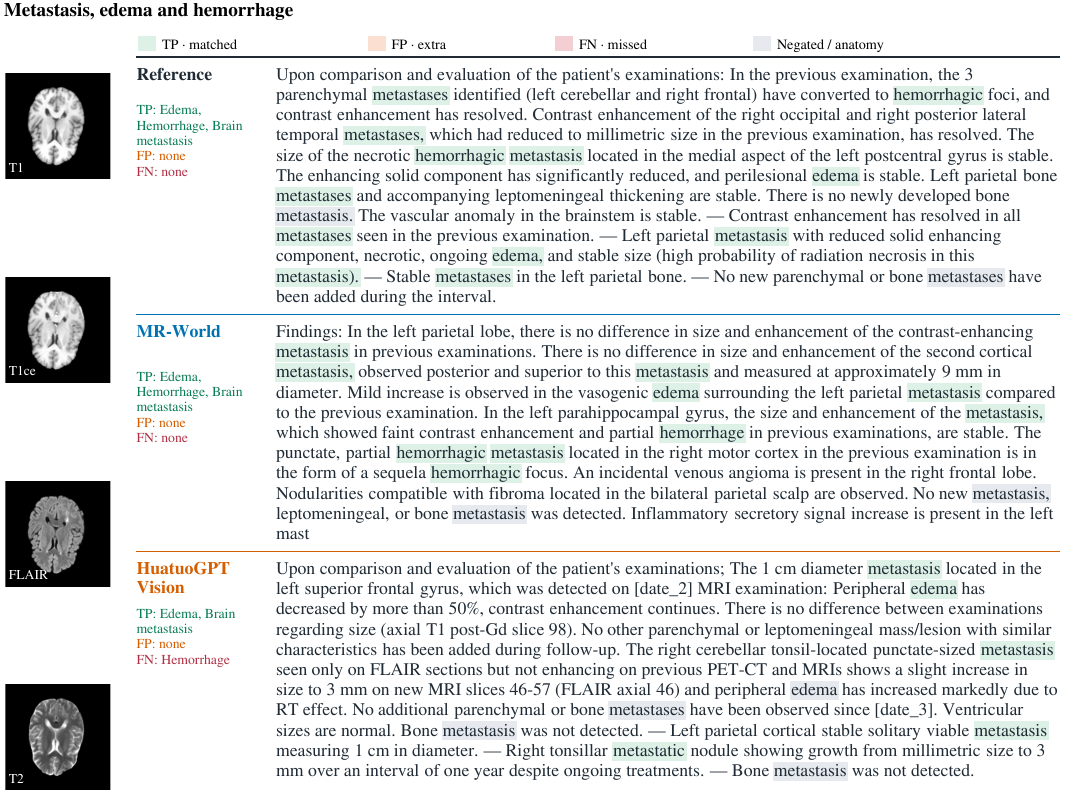}
\caption{\textbf{Complete report comparison.} MR-World recovers metastasis, edema and hemorrhage in this selected example. Four MRI contrasts accompany the complete reports. Colours mark matched, extra and missed disease mentions.}
\label{fig:report_single_column}
\end{figure*}

With the classifier and thresholds fixed, one-step dynamics raises macro-F1 from $0.1622$ to $0.1661$, micro-F1 from $0.4459$ to $0.4550$, and AUROC from $0.7133$ to $0.7195$ (\cref{tab:dynamics_ablation}). Weighted-BCE regret above the best available subset decreases from $0.0970$ to $0.0799$, a $17.6\%$ reduction. Two-step planning achieves the highest mAP ($0.2327$) and lowest regret ($0.0790$), with macro-F1 $0.1649$, micro-F1 $0.4526$ and AUROC $0.7178$.

\paragraph{Decision protocol.}
With all four contrasts available, the initial T1 state has three candidate acquisitions. A two-step search scores six ordered continuations through latent transitions and task values. An action mask excludes acquired or unavailable contrasts. After selection, one encoder forward recomputes the state from the updated observed subset. The controlled comparison fixes the final spatial--Belief classifier and thresholds. Training transitions supply observed successor states and realized task-cost changes. The gain network receives imagined successors during fitting, matching the inputs used for action selection. The final task prediction uses the updated observed state. Imagined states score candidate actions, so the comparison isolates their role in evidence selection.

\subsection{Belief-conditioned reporting}
\label{sec:exp_reports}
MR-World leads the evaluated trained report generators in keyword macro-F1, reaching $0.112/0.108$ with two/four contrasts, versus $0.085/0.099$ for HuatuoGPT-Vision (\cref{tab:report_comparison_main}). It also exceeds the fine-tuned Qwen2.5-VL, the closest backbone, by $0.056/0.041$, and reaches the highest MCC at both budgets. With two contrasts, MR-World leads all seven metrics. With four contrasts, MAIRA-2 and CheXagent lead micro-F1 and Jaccard, but their macro-F1 stays near $0.05$ and balanced accuracy near $0.50$, indicating gains concentrated on frequent labels.

In the selected study (\cref{fig:report_single_column}), MR-World recovers metastasis, edema and hemorrhage, while HuatuoGPT-Vision misses hemorrhage. Keyword matching does not verify lesion location; the Supplement provides complete decoder and disease-level results.

\section{Discussion and conclusion}
\label{sec:discussion}
MR-World learns Belief evidence dynamics for downstream interpretation and active acquisition. Its task adapters achieve leading mean segmentation Dice and report keyword macro-F1. Matched-path classification shows the benefit of adding Belief with frozen spatial features. Controlled dynamics improves acquisition regret under a common reader, and the policies lead internal and external acquisition Dice.

Spatial features preserve local image evidence for the current task. Belief adds disease context, and dynamics predict how a new contrast changes that context. Re-encoding reconnects the predicted update to the measured examination. Prospective studies can assess scan-time savings and report factuality.

\section*{LLM Usage Statement}
OpenAI Codex assisted throughout research planning, experimental and plotting code, saved-output analysis, and manuscript drafting and revision, including mathematical exposition, captions and tables. Evaluated report models are listed in the method and experiment sections. The authors retain responsibility for all claims, citations, code and evidence.

{
    \small
    \bibliographystyle{ieeenat_fullname}
    \bibliography{main}

\begin{thebibliography}{35}
\providecommand{\natexlab}[1]{#1}
\providecommand{\url}[1]{\texttt{#1}}
\expandafter\ifx\csname urlstyle\endcsname\relax
  \providecommand{\doi}[1]{doi: #1}\else
  \providecommand{\doi}{doi: \begingroup \urlstyle{rm}\Url}\fi

\bibitem[Asadi et~al.(2018)Asadi, Misra, and Littman]{asadi2018lipschitz}
Kavosh Asadi, Dipendra Misra, and Michael Littman.
\newblock Lipschitz continuity in model-based reinforcement learning.
\newblock In \emph{Proceedings of the 35th International Conference on Machine
  Learning}, pages 264--273. PMLR, 2018.

\bibitem[Assran et~al.(2023)Assran, Duval, Misra, Bojanowski, Vincent, Rabbat,
  LeCun, and Ballas]{assran2023ijepa}
Mahmoud Assran, Quentin Duval, Ishan Misra, Piotr Bojanowski, Pascal Vincent,
  Michael Rabbat, Yann LeCun, and Nicolas Ballas.
\newblock Self-supervised learning from images with a joint-embedding
  predictive architecture.
\newblock In \emph{Proceedings of the IEEE/CVF Conference on Computer Vision
  and Pattern Recognition (CVPR)}, pages 15619--15629, 2023.

\bibitem[Bai et~al.(2025)Bai, Chen, Liu, Wang, Ge, Song, Dang, Wang, Wang,
  Tang, Zhong, Zhu, Yang, Li, Wan, Wang, Ding, Fu, Xu, Ye, Zhang, Xie, Cheng,
  Zhang, Yang, Xu, and Lin]{bai2025qwen25vl}
Shuai Bai, Keqin Chen, Xuejing Liu, Jialin Wang, Wenbin Ge, Sibo Song, Kai
  Dang, Peng Wang, Shijie Wang, Jun Tang, Humen Zhong, Yuanzhi Zhu, Mingkun
  Yang, Zhaohai Li, Jianqiang Wan, Pengfei Wang, Wei Ding, Zheren Fu, Yiheng
  Xu, Jiabo Ye, Xi Zhang, Tianbao Xie, Zesen Cheng, Hang Zhang, Zhibo Yang,
  Haiyang Xu, and Junyang Lin.
\newblock {Qwen2.5-VL} technical report.
\newblock \emph{arXiv preprint arXiv:2502.13923}, 2025.

\bibitem[Baid et~al.(2021)Baid, Ghodasara, Mohan, Bilello, Calabrese, Colak,
  Farahani, Kalpathy-Cramer, Kitamura, Pati, et~al.]{baid2021brats}
Ujjwal Baid, Satyam Ghodasara, Suyash Mohan, Michel Bilello, Evan Calabrese,
  Errol Colak, Keyvan Farahani, Jayashree Kalpathy-Cramer, Felipe~C Kitamura,
  Sarthak Pati, et~al.
\newblock The {RSNA-ASNR-MICCAI} {BraTS} 2021 benchmark on brain tumor
  segmentation and radiogenomic classification.
\newblock \emph{arXiv preprint arXiv:2107.02314}, 2021.

\bibitem[Bakker et~al.(2020)Bakker, van Hoof, and
  Welling]{bakker2020experimental}
Tim Bakker, Herke van Hoof, and Max Welling.
\newblock Experimental design for {MRI} by greedy policy search.
\newblock In \emph{Advances in Neural Information Processing Systems}, 2020.

\bibitem[Bannur et~al.(2024)Bannur, Bouzid, Castro, Schwaighofer, Thieme,
  Bond-Taylor, Ilse, P{\'e}rez-Garc{\'i}a, Salvatelli, Sharma, Meissen, Ranjit,
  Srivastav, Gong, Codella, Falck, Oktay, Lungren, Wetscherek, Alvarez-Valle,
  and Hyland]{bannur2024maira2}
Shruthi Bannur, Kenza Bouzid, Daniel~C. Castro, Anton Schwaighofer, Anja
  Thieme, Sam Bond-Taylor, Maximilian Ilse, Fernando P{\'e}rez-Garc{\'i}a,
  Valentina Salvatelli, Harshita Sharma, Felix Meissen, Mercy Ranjit, Shaury
  Srivastav, Julia Gong, Noel C.~F. Codella, Fabian Falck, Ozan Oktay,
  Matthew~P. Lungren, Maria~Teodora Wetscherek, Javier Alvarez-Valle, and
  Stephanie~L. Hyland.
\newblock {MAIRA-2}: Grounded radiology report generation.
\newblock \emph{arXiv preprint arXiv:2406.04449}, 2024.

\bibitem[Bardes et~al.(2022)Bardes, Ponce, and LeCun]{bardes2022vicreg}
Adrien Bardes, Jean Ponce, and Yann LeCun.
\newblock {VICReg}: Variance-invariance-covariance regularization for
  self-supervised learning.
\newblock In \emph{International Conference on Learning Representations}, 2022.

\bibitem[Bernardino et~al.(2022)Bernardino, Jonsson, Loncaric,
  Mart{\'\i}~Castellote, Sitges, Clarysse, and Duchateau]{bernardino2022rl}
Gabriel Bernardino, Anders Jonsson, Filip Loncaric, Pablo-Miki
  Mart{\'\i}~Castellote, Marta Sitges, Patrick Clarysse, and Nicolas Duchateau.
\newblock Reinforcement learning for active modality selection during
  diagnosis.
\newblock In \emph{Medical Image Computing and Computer Assisted Intervention
  -- MICCAI 2022}, pages 592--601, 2022.

\bibitem[Chen et~al.(2024{\natexlab{a}})Chen, Gui, Ouyang, Gao, Chen, Chen,
  Wang, Cai, Ji, Wan, and Wang]{chen2024huatuogptvision}
Junying Chen, Chi Gui, Ruyi Ouyang, Anningzhe Gao, Shunian Chen, Guiming~Hardy
  Chen, Xidong Wang, Zhenyang Cai, Ke Ji, Xiang Wan, and Benyou Wang.
\newblock Towards injecting medical visual knowledge into multimodal {LLMs} at
  scale.
\newblock In \emph{Proceedings of the 2024 Conference on Empirical Methods in
  Natural Language Processing}, pages 7346--7370, 2024{\natexlab{a}}.

\bibitem[Chen et~al.(2024{\natexlab{b}})Chen, Varma, Xu, Paschali, Van~Veen,
  Johnston, Youssef, Blankemeier, Bluethgen, Altmayer, Valanarasu, Muneer,
  Reis, Cohen, Olsen, Abraham, Tsai, Beaulieu, Jitsev, Gatidis, Delbrouck,
  Chaudhari, and Langlotz]{chen2024chexagent}
Zhihong Chen, Maya Varma, Justin Xu, Magdalini Paschali, Dave Van~Veen, Andrew
  Johnston, Alaa Youssef, Louis Blankemeier, Christian Bluethgen, Stephan
  Altmayer, Jeya Maria~Jose Valanarasu, Mohamed Siddig~Eltayeb Muneer,
  Eduardo~Pontes Reis, Joseph~Paul Cohen, Cameron Olsen, Tanishq~Mathew
  Abraham, Emily~B. Tsai, Christopher~F. Beaulieu, Jenia Jitsev, Sergios
  Gatidis, Jean-Benoit Delbrouck, Akshay~S. Chaudhari, and Curtis~P. Langlotz.
\newblock A vision-language foundation model to enhance efficiency of chest
  {X}-ray interpretation.
\newblock \emph{arXiv preprint arXiv:2401.12208}, 2024{\natexlab{b}}.

\bibitem[Covert et~al.(2023)Covert, Qiu, Lu, Kim, White, and
  Lee]{covert2023dynamic}
Ian~Connick Covert, Wei Qiu, Mingyu Lu, Na~Yoon Kim, Nathan~J White, and Su-In
  Lee.
\newblock Learning to maximize mutual information for dynamic feature
  selection.
\newblock In \emph{Proceedings of the 40th International Conference on Machine
  Learning}, pages 6424--6447. PMLR, 2023.

\bibitem[Ding et~al.(2021)Ding, Yu, and Yang]{ding2021rfnet}
Yuhang Ding, Xin Yu, and Yi Yang.
\newblock {RFNet}: Region-aware fusion network for incomplete multi-modal brain
  tumor segmentation.
\newblock In \emph{Proceedings of the IEEE/CVF International Conference on
  Computer Vision (ICCV)}, pages 3975--3984, 2021.

\bibitem[{Forithmus} et~al.(2026){Forithmus}, {University of Zurich}, {NVIDIA},
  and {Istanbul Medipol University}]{mrrate2025}
{Forithmus}, {University of Zurich}, {NVIDIA}, and {Istanbul Medipol
  University}.
\newblock {MR-RATE}: A vision-language foundation model and dataset for
  magnetic resonance imaging.
\newblock \url{https://huggingface.co/datasets/Forithmus/MR-RATE}, 2026.

\bibitem[Gadgil et~al.(2024)Gadgil, Covert, and Lee]{gadgil2024dime}
Soham Gadgil, Ian Covert, and Su-In Lee.
\newblock Estimating conditional mutual information for dynamic feature
  selection.
\newblock In \emph{International Conference on Learning Representations}, 2024.

\bibitem[Hafner et~al.(2020)Hafner, Lillicrap, Ba, and
  Norouzi]{hafner2020dreamer}
Danijar Hafner, Timothy Lillicrap, Jimmy Ba, and Mohammad Norouzi.
\newblock Dream to control: Learning behaviors by latent imagination.
\newblock In \emph{International Conference on Learning Representations}, 2020.

\bibitem[Hafner et~al.(2025)Hafner, Pasukonis, Ba, and
  Lillicrap]{hafner2023dreamerv3}
Danijar Hafner, Jurgis Pasukonis, Jimmy Ba, and Timothy Lillicrap.
\newblock Mastering diverse control tasks through world models.
\newblock \emph{Nature}, 640:\penalty0 647--653, 2025.

\bibitem[Hansen et~al.(2024)Hansen, Su, and Wang]{hansen2024tdmpc2}
Nicklas Hansen, Hao Su, and Xiaolong Wang.
\newblock {TD-MPC2}: Scalable, robust world models for continuous control.
\newblock In \emph{International Conference on Learning Representations}, 2024.

\bibitem[Hatamizadeh et~al.(2022)Hatamizadeh, Nath, Tang, Yang, Roth, and
  Xu]{hatamizadeh2022swin}
Ali Hatamizadeh, Vishwesh Nath, Yucheng Tang, Dong Yang, Holger~R. Roth, and
  Daguang Xu.
\newblock {Swin UNETR}: Swin transformers for semantic segmentation of brain
  tumors in {MRI} images.
\newblock In \emph{Brainlesion: Glioma, Multiple Sclerosis, Stroke and
  Traumatic Brain Injuries}, pages 272--284, 2022.

\bibitem[Kong et~al.(2026)Kong, He, Xia, Ge, and Li]{kong2026cekworld}
Jindi Kong, Yuting He, Cong Xia, Rongjun Ge, and Shuo Li.
\newblock {MRI} contrast enhancement kinetics world model.
\newblock In \emph{Proceedings of the IEEE/CVF Conference on Computer Vision
  and Pattern Recognition (CVPR)}, pages 1288--1299, 2026.

\bibitem[LaBella et~al.(2023)LaBella, Adewole, Alonso-Basanta, Altes, Anwar,
  Baid, Bergquist, Bhalerao, Chen, Chung, et~al.]{labella2023men}
Dominic LaBella, Maruf Adewole, Michelle Alonso-Basanta, Talissa Altes,
  Syed~Muhammad Anwar, Ujjwal Baid, Timothy Bergquist, Radhika Bhalerao, Sully
  Chen, Verena Chung, et~al.
\newblock The {ASNR-MICCAI} brain tumor segmentation ({BraTS}) challenge 2023:
  Intracranial meningioma.
\newblock \emph{arXiv preprint arXiv:2305.07642}, 2023.

\bibitem[Li and Oliva(2021)]{li2021gsmrl}
Yang Li and Junier Oliva.
\newblock Active feature acquisition with generative surrogate models.
\newblock In \emph{Proceedings of the 38th International Conference on Machine
  Learning}, pages 6450--6459. PMLR, 2021.

\bibitem[Liu et~al.(2023)Liu, Wei, Lu, Sun, Wang, and Zheng]{liu2023m3ae}
Hong Liu, Dong Wei, Donghuan Lu, Jinghan Sun, Liansheng Wang, and Yefeng Zheng.
\newblock {M3AE}: Multimodal representation learning for brain tumor
  segmentation with missing modalities.
\newblock In \emph{Proceedings of the AAAI Conference on Artificial
  Intelligence}, pages 1657--1665, 2023.

\bibitem[Ma et~al.(2019)Ma, Tschiatschek, Palla, Hern{\'a}ndez-Lobato, Nowozin,
  and Zhang]{ma2019eddi}
Chao Ma, Sebastian Tschiatschek, Konstantina Palla, Jos{\'e}~Miguel
  Hern{\'a}ndez-Lobato, Sebastian Nowozin, and Cheng Zhang.
\newblock {EDDI}: Efficient dynamic discovery of high-value information with
  partial {VAE}.
\newblock In \emph{Proceedings of the 36th International Conference on Machine
  Learning}, pages 4234--4243. PMLR, 2019.

\bibitem[Pineda et~al.(2020)Pineda, Basu, Romero, Calandra, and
  Drozdzal]{pineda2020active}
Luis Pineda, Sumana Basu, Adriana Romero, Roberto Calandra, and Michal
  Drozdzal.
\newblock Active {MR} k-space sampling with reinforcement learning.
\newblock In \emph{Medical Image Computing and Computer Assisted Intervention
  -- MICCAI 2020}, pages 23--33, 2020.

\bibitem[{Qwen Team}(2024)]{qwen2025qwen25}
{Qwen Team}.
\newblock {Qwen2.5} technical report.
\newblock \emph{arXiv preprint arXiv:2412.15115}, 2024.

\bibitem[Rheude et~al.(2025)Rheude, Eils, and Wild]{rheude2025cama}
Tillmann Rheude, Roland Eils, and Benjamin Wild.
\newblock Cohort-based active modality acquisition.
\newblock \emph{arXiv preprint arXiv:2505.16791}, 2025.

\bibitem[Shim et~al.(2018)Shim, Hwang, and Yang]{shim2018jafa}
Hajin Shim, Sung~Ju Hwang, and Eunho Yang.
\newblock Joint active feature acquisition and classification with
  variable-size set encoding.
\newblock In \emph{Advances in Neural Information Processing Systems}, 2018.

\bibitem[Valancius et~al.(2024)Valancius, Lennon, and Oliva]{valancius2024aco}
Michael Valancius, Maxwell Lennon, and Junier Oliva.
\newblock Acquisition conditioned oracle for nongreedy active feature
  acquisition.
\newblock In \emph{Proceedings of the 41st International Conference on Machine
  Learning}, pages 48957--48975. PMLR, 2024.

\bibitem[Wang et~al.(2026)Wang, Zheng, Bao, Peng, Woo, Shan, and
  Yuan]{wang2026brainwm}
Chenhui Wang, Boyun Zheng, Liuxin Bao, Zhihao Peng, Peter Y.~M. Woo, Hongming
  Shan, and Yixuan Yuan.
\newblock {Brain-WM}: Brain glioblastoma world model.
\newblock \emph{arXiv preprint arXiv:2603.07562}, 2026.

\bibitem[Wang et~al.(2023)Wang, Chen, Ma, Avery, Hull, and
  Carneiro]{wang2023shaspec}
Hu Wang, Yuanhong Chen, Congbo Ma, Jodie Avery, Louise Hull, and Gustavo
  Carneiro.
\newblock Multi-modal learning with missing modality via shared-specific
  feature modelling.
\newblock In \emph{Proceedings of the IEEE/CVF Conference on Computer Vision
  and Pattern Recognition (CVPR)}, pages 15878--15887, 2023.

\bibitem[Zambrano~Chaves et~al.(2025)Zambrano~Chaves, Huang, Xu, Xu, Usuyama,
  Zhang, Wang, Xie, Khademi, Yang, Awadalla, Gong, Hu, Yang, Li, Gao, Gu, Wong,
  Wei, Naumann, Chen, Lungren, Chaudhari, Yeung-Levy, Langlotz, Wang, and
  Poon]{zambranochaves2025llavarad}
Juan~Manuel Zambrano~Chaves, Shih-Cheng Huang, Yanbo Xu, Hanwen Xu, Naoto
  Usuyama, Sheng Zhang, Fei Wang, Yujia Xie, Mahmoud Khademi, Ziyi Yang, Hany
  Awadalla, Julia Gong, Houdong Hu, Jianwei Yang, Chunyuan Li, Jianfeng Gao, Yu
  Gu, Cliff Wong, Mu Wei, Tristan Naumann, Muhao Chen, Matthew~P. Lungren,
  Akshay Chaudhari, Serena Yeung-Levy, Curtis~P. Langlotz, Sheng Wang, and
  Hoifung Poon.
\newblock A clinically accessible small multimodal radiology model and
  evaluation metric for chest {X}-ray findings.
\newblock \emph{Nature Communications}, 16:\penalty0 3108, 2025.

\bibitem[Zhang et~al.(2022)Zhang, He, Yang, Li, Wei, Huang, Zhang, He, and
  Zheng]{zhang2022mmformer}
Yao Zhang, Nanjun He, Jiawei Yang, Yuexiang Li, Dong Wei, Yawen Huang, Yang
  Zhang, Zhiqiang He, and Yefeng Zheng.
\newblock {mmFormer}: Multimodal medical transformer for incomplete multimodal
  learning of brain tumor segmentation.
\newblock In \emph{Medical Image Computing and Computer Assisted Intervention
  -- MICCAI 2022}, pages 107--117, 2022.

\bibitem[Zhao et~al.(2026)Zhao, Chen, Gao, Wan, Li, Liu, and
  Liu]{zhao2026corewm}
Lin Zhao, Bowen Chen, Qiaohui Gao, Shaowen Wan, Xiang Li, Wei Liu, and Tianming
  Liu.
\newblock {CoRe-WM}: Conditioned response-state world modeling for longitudinal
  treatment-response prediction in breast {DCE-MRI}.
\newblock \emph{arXiv preprint arXiv:2610.25333}, 2026.

\bibitem[Zhou et~al.(2025)Zhou, Pan, LeCun, and Pinto]{zhou2024dinowm}
Gaoyue Zhou, Hengkai Pan, Yann LeCun, and Lerrel Pinto.
\newblock {DINO-WM}: World models on pre-trained visual features enable
  zero-shot planning.
\newblock In \emph{Proceedings of the 42nd International Conference on Machine
  Learning}, pages 79115--79135. PMLR, 2025.

\bibitem[Zhu et~al.(2025)Zhu, Wang, Chen, Liu, Ye, Gu, Tian, Duan, Su, Shao,
  et~al.]{zhu2025internvl3}
Jinguo Zhu, Weiyun Wang, Zhe Chen, Zhaoyang Liu, Shenglong Ye, Lixin Gu, Hao
  Tian, Yuchen Duan, Weijie Su, Jie Shao, et~al.
\newblock {InternVL3}: Exploring advanced training and test-time recipes for
  open-source multimodal models.
\newblock \emph{arXiv preprint arXiv:2504.10479}, 2025.

\end{thebibliography}
}

\clearpage
\setcounter{section}{0}
\setcounter{figure}{0}
\setcounter{table}{0}
\setcounter{equation}{0}
\setcounter{proposition}{0}
\setcounter{corollary}{0}
\renewcommand{\thesection}{S\arabic{section}}
\renewcommand{\thefigure}{S\arabic{figure}}
\renewcommand{\thetable}{S\arabic{table}}
\renewcommand{\theequation}{S\arabic{equation}}
\renewcommand{\theproposition}{S\arabic{proposition}}
\renewcommand{\thecorollary}{S\arabic{corollary}}
\renewcommand{\theHsection}{S\arabic{section}}
\renewcommand{\theHfigure}{S\arabic{figure}}
\renewcommand{\theHtable}{S\arabic{table}}
\renewcommand{\theHequation}{S\arabic{equation}}
\providecommand{\theHproposition}{}
\renewcommand{\theHproposition}{S\arabic{proposition}}
\providecommand{\theHcorollary}{}
\renewcommand{\theHcorollary}{S\arabic{corollary}}

\maketitlesupplementary
\section{Complete mathematical analysis}
\label{sec:proofs}
The analysis fixes the fitted encoder, task read-out and planner in evaluation mode. A study has a finite set of available contrasts. Each acquired subset defines an observed reference state through the same preprocessing and encoder. Imagined states approximate these reference states. The costs below use one fixed task read-out and one fixed utility definition. This setting permits direct perturbation bounds without assuming that the Belief state is a sufficient Markov statistic. Lipschitz model-based analysis provides the underlying perturbation argument~\cite{asadi2018lipschitz}.

\subsection{Notation and assumptions}
Let $v$ be the current observed state and $\mathcal A(v)$ the nonempty set of feasible next contrasts. Acquired or unavailable contrasts are excluded. For action $a$, write $v_a$ for the state obtained by encoding the updated real subset, and $D(v,a)$ for the imagined successor. Let $c_a\in\R$ be its reference cost. Lower costs are preferred; a task gain can be converted to a cost by changing its sign.

The predicted score is
\begin{equation}
\widehat c_a=q_v(D(v,a),a).
\label{eq:score}
\end{equation}
The subscript $v$ means that current-state inputs are held fixed. Known masks, actions and budget inputs also remain fixed when states are compared. Use the following pointwise assumptions, uniformly over the finite candidate actions:
\begin{align}
\|D(v,a)-v_a\|&\le\epsilon,\label{eq:transition}\\
|q_v(u,a)-q_v(w,a)|&\le M\|u-w\|,\label{eq:lip}\\
|q_v(v_a,a)-c_a|&\le\eta.\label{eq:calibration}
\end{align}
In Eq.~\eqref{eq:lip}, $u=D(v,a)$ and $w=v_a$. Here $\epsilon$ is transition error, $M$ is score sensitivity, and $\eta$ is score error at the observed successor. The last quantity is value approximation error, not probability calibration. It also includes any mismatch between the reader used to fit the value and the reader used to define $c_a$.

\subsection{One-step action stability}
\begin{proposition}[One-step decision bound]
\label{prop:one}
Under Eqs.~\eqref{eq:transition}--\eqref{eq:calibration}, let $\widehat a\in\argmin_a\widehat c_a$ and $a^\star\in\argmin_a c_a$. Then
\begin{equation}
0\le c_{\widehat a}-c_{a^\star}\le 2(M\epsilon+\eta).
\label{eq:oneregret}
\end{equation}
If $a^\star$ is unique and its cost gap to every other feasible action exceeds $2(M\epsilon+\eta)$, the predicted minimizer equals $a^\star$.
\end{proposition}
\begin{proof}
By the triangle inequality, for every feasible action,
\begin{equation}
\begin{aligned}
|\widehat c_a-c_a|
&\le |q_v(D(v,a),a)-q_v(v_a,a)|\\
&\quad+|q_v(v_a,a)-c_a|\\
&\le M\epsilon+\eta=:b.
\end{aligned}
\end{equation}
The minimizing property of $\widehat a$ gives
\begin{equation}
\begin{aligned}
c_{\widehat a}-c_{a^\star}
&=(c_{\widehat a}-\widehat c_{\widehat a})
+(\widehat c_{\widehat a}-\widehat c_{a^\star})\\
&\quad+(\widehat c_{a^\star}-c_{a^\star})\\
&\le b+0+b=2b.
\end{aligned}
\end{equation}
Optimality of $a^\star$ supplies the lower bound. For any $a\ne a^\star$, the strict gap assumption yields
\begin{equation}
\widehat c_a-\widehat c_{a^\star}
\ge c_a-c_{a^\star}-2b>0,
\end{equation}
so $a^\star$ is also the unique predicted minimizer.
\end{proof}
This proves the main-paper decision-stability proposition. The same argument preserves any pairwise ordering whose reference cost separation exceeds $2b$. It separates two routes to better selection: more accurate successor prediction and more accurate task valuation at those successors.

\subsection{Finite-horizon planning with pair-input values}
Consider a finite nonempty set $\mathcal S_H$ of feasible length-$H$ acquisition sequences without repeated contrasts. Each sequence $s=(a_1,\ldots,a_H)$ defines observed reference states $v_h(s)$ and imagined states
\begin{equation}
\widehat v_0=v_0,\qquad
\widehat v_h=D_h(\widehat v_{h-1},a_h).
\end{equation}
An observed reference state encodes the corresponding real subset; it is not obtained by advancing the learned dynamics. The transition map $D_h$ includes any fixed state normalization used by the fitted planner.

Assume, along each candidate sequence,
\begin{align}
\|D_h(u,a_h)-D_h(w,a_h)\|
&\le L_h\|u-w\|,\label{eq:lh}\\
\|D_h(v_{h-1},a_h)-v_h\|&\le\epsilon_h.
\label{eq:epsh}
\end{align}
In Eq.~\eqref{eq:lh}, $u=\widehat v_{h-1}$ and $w=v_{h-1}$. The constants are uniform over $\mathcal S_H$. Define
\begin{equation}
E_0=0,\qquad E_h=L_hE_{h-1}+\epsilon_h.
\label{eq:recursion}
\end{equation}
We allow the value model to read both the preceding and successor states, as in the classification gain network. Write $q_h(u,w;s)$ for its cost contribution and assume
\begin{equation}
\begin{aligned}
&|q_h(\widehat v_{h-1},\widehat v_h;s)
-q_h(v_{h-1},v_h;s)|\\
&\quad\le M_h^-\|\widehat v_{h-1}-v_{h-1}\|
+M_h^+\|\widehat v_h-v_h\|,
\end{aligned}
\label{eq:pairlip}
\end{equation}
and $|q_h(v_{h-1},v_h;s)-c_h(s)|\le\eta_h$.
All non-state inputs in $s$ are held fixed. For a successor-only score, set $M_h^-=0$.

Define the reference and predicted objectives by
\begin{align}
J(s)&=\sum_{h=1}^H c_h(s),\\
\widehat J(s)&=\sum_{h=1}^H
\left[q_h(\widehat v_{h-1},\widehat v_h;s)-\beta\delta_h(s)\right].
\end{align}
Here $\delta_h$ is an optional disagreement bonus with $|\delta_h(s)|\le\bar\delta_h$. It need not be calibrated information gain.

\begin{proposition}[Finite-rollout decision bound]
\label{prop:finite}
Under the preceding assumptions,
\begin{equation}
\|\widehat v_h-v_h\|\le E_h
=\sum_{j=1}^{h}\epsilon_j\prod_{k=j+1}^{h}L_k.
\label{eq:unrolled}
\end{equation}
Let $\xi\ge0$ and suppose $\widehat J(\widehat s)\le\min_s\widehat J(s)+\xi$. Then
\begin{equation}
0\le J(\widehat s)-\min_sJ(s)\le2B_H+\xi,
\label{eq:supp_rollout}
\end{equation}
where
\begin{equation}
B_H=\sum_{h=1}^H
\left(M_h^-E_{h-1}+M_h^+E_h+\eta_h+|\beta|\bar\delta_h\right).
\label{eq:bh}
\end{equation}
An empty product in Eq.~\eqref{eq:unrolled} equals one.
\end{proposition}
\begin{proof}
Split each transition error at the observed preceding state:
\begin{equation}
\begin{aligned}
\|\widehat v_h-v_h\|
&\le\|D_h(\widehat v_{h-1},a_h)-D_h(v_{h-1},a_h)\|\\
&\quad+\|D_h(v_{h-1},a_h)-v_h\|\\
&\le L_h\|\widehat v_{h-1}-v_{h-1}\|+\epsilon_h.
\end{aligned}
\end{equation}
Induction from $E_0=0$ gives Eq.~\eqref{eq:recursion}. Expanding that recursion gives Eq.~\eqref{eq:unrolled}. Equations~\eqref{eq:pairlip} and \eqref{eq:bh}, together with calibration and the bounded bonus, imply
\begin{equation}
|\widehat J(s)-J(s)|\le B_H
\quad\text{for every }s\in\mathcal S_H.
\end{equation}
For $s^\star\in\argmin_sJ(s)$,
\begin{equation}
\begin{aligned}
J(\widehat s)&\le\widehat J(\widehat s)+B_H\\
&\le\widehat J(s^\star)+\xi+B_H\\
&\le J(s^\star)+2B_H+\xi.
\end{aligned}
\end{equation}
The lower bound follows from optimality of $s^\star$.
\end{proof}

\begin{corollary}[Fixed-horizon consistency]
For fixed finite $H$, bounded $L_h,M_h^-,M_h^+$, and $\beta=\xi=0$, uniform $\epsilon_h,\eta_h\to0$ imply that the bound in Eq.~\eqref{eq:supp_rollout} tends to zero.
\end{corollary}
\begin{proof}
Every $E_h$ in Eq.~\eqref{eq:unrolled} is a finite sum of vanishing errors multiplied by bounded finite products. Thus every term of $B_H$ vanishes.
\end{proof}

\paragraph{Connection to the implemented search.}
Exhaustive comparison of the candidate sequences gives $\xi=0$. The default $\beta=0$ removes the disagreement term. A terminal-only objective is covered by setting all nonterminal score and cost contributions to zero. With all contrasts available, T1-start acquisition to three contrasts has six ordered two-action continuations. Longer imagined horizons are not needed for this budget.

\paragraph{Real-image re-grounding.}
After one real acquisition, the encoder recomputes the state from the updated observed subset. At that point, prediction error relative to this fixed encoder's observed reference resets to zero. This does not remove task error in the encoder or reader. The proposition compares complete candidate sequences for the stated objective; it does not assert global terminal optimality for arbitrary greedy or receding-horizon policies.

\subsection{Shared-subset targets and path consistency}
A deterministic observation encoder maps the same acquired subset to the same target, independent of acquisition order. Learned transitions need not commute. We quantify what their shared endpoint supervision actually constrains.

Let paths $p,p'$ end at the same subset $m$. Let $\widehat z_p,\widehat z_{p'}\in\R^{R\times d}$ be their predicted endpoints and $\bar z_m$ the shared target from one fixed target-encoder snapshot. Assume every compared token is nonzero. Define tokenwise unit normalization $\nu$ and the RMS token norm by
\begin{equation}
\nu(z)_r=\frac{z_r}{\|z_r\|_2},\qquad
\|z\|_{\rm tok}^2=\frac1R\sum_{r=1}^R\|z_r\|_2^2.
\end{equation}
For each path, let
\begin{equation}
\ell_p=\frac1R\sum_{r=1}^R
\left[1-\cos(\widehat z_{p,r},\bar z_{m,r})\right].
\end{equation}

\begin{proposition}[Shared-target directional consistency]
\label{prop:shared}
The two normalized endpoints satisfy
\begin{equation}
\|\nu(\widehat z_p)-\nu(\widehat z_{p'})\|_{\rm tok}
\le\sqrt{2\ell_p}+\sqrt{2\ell_{p'}}.
\label{eq:shared}
\end{equation}
\end{proposition}
\begin{proof}
For nonzero $x,y$, unit normalization gives
\begin{equation}
\begin{aligned}
\|\nu(x)-\nu(y)\|_2^2
&=\|\nu(x)\|_2^2+\|\nu(y)\|_2^2
-2\nu(x)^\top\nu(y)\\
&=2[1-\cos(x,y)].
\end{aligned}
\end{equation}
Averaging over tokens yields
$\|\nu(\widehat z_p)-\nu(\bar z_m)\|_{\rm tok}=\sqrt{2\ell_p}$, and likewise for $p'$. The triangle inequality through $\nu(\bar z_m)$ proves Eq.~\eqref{eq:shared}.
\end{proof}
The proposition establishes agreement of directions for the supervised endpoints. It requires neither a commutative transition operator nor equality of intermediate states. It does not assert consistency of paths whose endpoint errors are uncontrolled. Cosine loss alone also does not control raw-state magnitude: $\widehat z_p=t\bar z_m$ has zero cosine error for every $t>0$. Consequently, directional loss cannot be substituted for $\epsilon$ in Eq.~\eqref{eq:transition} for a scale-sensitive value model. The MR-RATE adaptation additionally supervises normalized coordinates and successor logits.

\subsection{Source preservation in additive Belief adaptation}
Let frozen spatial logits be $\ell^s(x)$ and augmented logits be
\begin{equation}
\ell_\theta(x)=\ell^s(x)+r_\theta(x).
\end{equation}
The implemented residual includes the disease gate and read-out scale. A zero-initialized final projection gives $r_{\theta_0}=0$ for every input, even when the gates themselves are nonzero. Fix the fitting samples and let $R(\theta)$ be empirical weighted BCE. Let $p^s=\sigma(\ell^s)$ and define
\begin{align}
K(\theta)&=\overline{\KL\!\left(\Ber(p^s_k)\,\|\,\Ber(\sigma(\ell_{\theta,k}))\right)},\\
A(\theta)&=\overline{(\ell_{\theta,k}-\ell^s_k)^2},\\
F(\theta)&=R(\theta)+\lambda_K K(\theta)+\lambda_A A(\theta),
\label{eq:objective}
\end{align}
where bars average the same fitting examples and disease labels, and $\lambda_K,\lambda_A\ge0$. The fitting code uses $0.2$ and $0.001$, respectively.

\begin{proposition}[Conditional empirical source bound]
\label{prop:source}
The augmented model contains the frozen spatial predictor exactly. If a fitted parameter $\widehat\theta$ satisfies
$F(\widehat\theta)\le F(\theta_0)+\Delta$ for $\Delta\ge0$, then
\begin{equation}
R(\widehat\theta)\le R(\theta_0)+\Delta.
\end{equation}
\end{proposition}
\begin{proof}
At initialization, $\ell_{\theta_0}=\ell^s$, so $K(\theta_0)=A(\theta_0)=0$ and $F(\theta_0)=R(\theta_0)$. Nonnegativity of KL, squared distance and their weights gives
\begin{equation}
R(\widehat\theta)\le F(\widehat\theta)
\le F(\theta_0)+\Delta=R(\theta_0)+\Delta.
\end{equation}
\end{proof}
For Bernoulli logits, the implemented teacher-preservation term equals BCE against teacher probabilities minus teacher entropy. This is exactly the KL in Eq.~\eqref{eq:objective}, up to numerical rounding. The proposition is conditional on the attained fitting objective. It guarantees exact initialization and empirical source containment; it does not guarantee that every optimizer update improves macro-F1 on unseen patients.

\subsection{Scope of the guarantees}
These conditional guarantees concern fixed fitted models. Training averages do not certify uniform errors on new patients. Weighted-BCE regret does not directly bound macro-F1, Dice or clinical factuality; fixed-horizon consistency is not optimizer convergence.

\section{Implementation essentials}
\label{sec:implementation}
\paragraph{Observed evidence and adapters.}
Registered $128^3$ crops use T1, T1ce, T2 and FLAIR. Model wrappers map contrast names to their native channel order. Unacquired branches are zeroed before fusion. Four $256$-dimensional Belief tokens represent anatomy, lesion, semantics and uncertainty. Task adapters instantiate a common evidence-transition interface with task-specific fitted weights. Segmentation uses Swin features, Belief-conditioned FiLM and full-to-partial distillation. Reporting uses a resampler and Qwen2.5-7B LoRA decoder; inference reads observed Belief rather than an imagined terminal state.

\paragraph{Spatial--Belief classification.}
The frozen mmFormer bottleneck has an $8^3$ grid with 256 channels. Pooling yields four spatial tokens, concatenated with four Belief tokens to form $u\in\R^{8\times256}$. A $1024\rightarrow256\rightarrow37$ spatial MLP supplies source logits. Disease queries attend to Belief through 128-dimensional keys and values. Their $384\rightarrow128\rightarrow1$ residual MLP has a zero-initialized output, so
\begin{equation}
\ell_k=\ell^s_k+\alpha\sigma(g_k)f([h;A_kV(b)]),\quad g_k=-2,
\label{eq:gated}
\end{equation}
starts exactly at the source prediction. The spatial branch stays frozen. Positive BCE weights are clipped to $[1,10]$; teacher KL and squared-logit penalties have weights $0.2$ and $0.001$. Candidate residual scales are $0.25,0.5,1$; the selected scale is one.

\paragraph{Fitting and decisions.}
Spatial continuation and residual fitting each use 3,000 updates; the dynamics ensemble uses five two-layer members and 2,000 updates. Batch size is 64 and the reader learning rate is $10^{-4}$. Seed-20261113 patient shuffling reserves one fifth of the fitting population for thresholds, with the remainder fitting the residual. Thresholds maximize F1 over 37 values in $[0.05,0.95]$. Per-label values shrink toward the global threshold with weight $n_k/(n_k+20)$; predictions use strict probability $>$ threshold. Fitted seeds are 11, 22 and 33. The inherited spatial reader has already seen the fitting population.

\paragraph{Acquisition and matched controls.}
Each action reveals one available contrast after T1. Dynamics predict successors; the value function scores them; the selected real image re-encodes the state. Hidden candidates contribute no features before selection. Gate-oracle alone inspects candidate images. No-dynamics, one-step and two-step controls share the classifier, thresholds, observations and action masks. RL and gain controls are common-state adaptations. Swin-aligned policy refitting uses 2,000 updates, batch 64, and value/dynamics learning rates $10^{-4}/(5\times10^{-6})$; MEN images and masks do not fit the model.

\paragraph{Evaluation scope.}
\label{sec:data}
The 181-examination MR-RATE classification cohort also selects recipes; the inspected 274-examination official follow-up does not confirm its advantage. Four GLI evaluation patients have another pretraining visit. The MEN seed-11 fit was designated after inspecting MEN outcomes. All 1,000 MEN examinations remain included; 27 tumors lie outside the common crop. BraTS supplies tumor masks~\cite{baid2021brats,labella2023men}; MR-RATE supplies report-derived pathology labels~\cite{mrrate2025}.

\section{Scoring and visualization}
\label{sec:evaluation}
\paragraph{Segmentation.}
Sigmoid probabilities $>0.5$ define each regional mask. Dice is $(2|P\cap G|+10^{-6})/(|P|+|G|+10^{-6})$; two empty masks score one. ET/WT/TC scores are averaged per examination. Budget-average Dice averages two- and three-contrast scores within examination. Policy runs are averaged before computing study SD. There is no inference-time augmentation. All policies within a cohort share the fixed segmentor. MEN's single-fit SD describes variation across examinations.

\paragraph{Classification and dynamics.}
Macro-F1 averages all 37 labels, assigning zero to a zero denominator. AUROC and noninterpolated AP use labels with at least ten positive fitting studies and both evaluation outcomes. Three-fit SD uses the sample estimator. Recipes maximize mean three-contrast macro-F1, with AUROC as tie-breaker. For feasible subsets $\mathcal M_i(n)$, the fixed-reader regret is
\begin{equation}
\begin{aligned}
C_i(m)&=-\frac1{37}\sum_k\left[w_ky_{ik}\log p_{ik}(m)\right.\\
&\qquad\left.+(1-y_{ik})\log(1-p_{ik}(m))\right],\\
\mathrm{Regret}_i&=C_i(\widehat m_i)-\min_{m\in\mathcal M_i(n)}C_i(m).
\end{aligned}
\label{eq:regretmetric}
\end{equation}
The diagnostic minimum uses outcome labels after selection; policies never receive these labels.

\paragraph{Reporting.}
All generators use the same 37-label keyword extractor and 270 complete examinations from 173 patients. Macro-/micro-F1, balanced accuracy, MCC and Jaccard measure label agreement; BLEU-4 and ROUGE-L measure text overlap. The displayed SD uses 5,000 patient-bootstrap draws, retaining all visits and a fixed checkpoint. Report scores and SDs are multiplied by 100. Archived outputs reproduce all 18 checked model--budget scores; checkpoint loading and first-batch replay pass, while the complete original fitting launch configuration remains unavailable. Disease-label agreement does not validate location, laterality, size, negation or temporal change. Report illustrations were selected post hoc; no blinded clinical factuality assessment has been completed.

\paragraph{Attention and posterior uncertainty.}
An independent visualization adapter reads frozen Swin memory with three role queries. Head-averaged patch attention $a_j$ is displayed relative to uniform as $Na_j$. Each response type uses a fixed pooled 99th-percentile range and power $0.35$. Twenty posterior samples of lesion/semantic residual weights yield WT mutual information
\begin{equation}
\widehat I=h\!\left(\frac1{20}\sum_s p^{(s)}\right)
-\frac1{20}\sum_s h(p^{(s)}),
\end{equation}
where $h$ is Bernoulli entropy. The logarithmic display range is $10^{-9}$--$10^{-4}$ nats. This is conditional epistemic variation, not a calibrated error probability. Role names do not establish disentanglement, and the visualization adapter does not supply benchmark task scores. Segmentation panels retain a common plane and reference-defined ROI; corner values are volume Dice.

\onecolumn
\captionsetup{hypcap=false}
\section{Population statistics}
\label{sec:additional_statistics}
The descriptive MR-RATE summary pools 5,153 examinations from 2,915 distinct patients, without pooling model performance. Patient identities were checked before adding positive-patient counts. The population has 2,863 female and 2,290 male examinations; age is 55 [44,65] years (median [IQR]). Scanner vendors are Philips (2,979), Siemens (1,986) and GE (188); field strengths are 3 T (2,799), 1.5 T (2,351) and other recorded values (3). All four contrasts are available in 5,059 examinations. Report length is 198 [152,260] words, and 4,181 examinations have at least two positive pathology labels. Table~\ref{tab:labels_extra} retains all 37 categories and all examinations. A patient's label is positive if any examination is positive.
\begin{center}
\captionof{table}{\textbf{Complete 37-label support on MR-RATE.} Report-derived labels; a positive patient has at least one positive examination. All 37 categories are shown.}
\label{tab:labels_extra}
\small\setlength{\tabcolsep}{6pt}\renewcommand{\arraystretch}{1.04}
\begin{tabularx}{\linewidth}{@{}>{\raggedright\arraybackslash}Xrr@{}}
\toprule
Pathology & Studies, n (\%) & Patients, n \\
\midrule
Gliosis & 2,153 (41.8\%) & 1,456 \\
Brain metastasis & 2,957 (57.4\%) & 1,310 \\
Cerebral edema & 2,253 (43.7\%) & 1,268 \\
Meningioma & 1,170 (22.7\%) & 792 \\
Ventriculomegaly & 691 (13.4\%) & 559 \\
Cerebral atrophy & 657 (12.7\%) & 539 \\
Cerebral hemorrhage & 577 (11.2\%) & 462 \\
Glioma & 416 (8.1\%) & 320 \\
Cavernoma & 321 (6.2\%) & 244 \\
Cerebral infarction & 266 (5.2\%) & 223 \\
Mastoiditis & 274 (5.3\%) & 211 \\
Encephalomalacia & 293 (5.7\%) & 205 \\
Pituitary adenoma & 183 (3.6\%) & 168 \\
Schwannoma & 238 (4.6\%) & 162 \\
Silent microhemorrhage & 191 (3.7\%) & 144 \\
Lacunar infarct & 146 (2.8\%) & 122 \\
Empty sella & 128 (2.5\%) & 104 \\
Cerebellar degeneration & 93 (1.8\%) & 89 \\
Skull hyperostosis & 101 (2.0\%) & 86 \\
Arachnoid cyst & 77 (1.5\%) & 66 \\
Brain lipoma & 53 (1.0\%) & 48 \\
Chronic mastoiditis & 48 (0.9\%) & 46 \\
Spinal cord compression & 44 (0.9\%) & 42 \\
Subdural hemorrhage & 32 (0.6\%) & 30 \\
Disc herniation & 30 (0.6\%) & 30 \\
Intracranial aneurysm & 41 (0.8\%) & 24 \\
CNS demyelination & 31 (0.6\%) & 24 \\
Pineal cyst & 27 (0.5\%) & 23 \\
Cavum septum pellucidum & 25 (0.5\%) & 22 \\
Foraminal stenosis & 20 (0.4\%) & 19 \\
Spinal stenosis & 21 (0.4\%) & 18 \\
Watershed infarct & 18 (0.3\%) & 16 \\
Mega cisterna magna & 13 (0.3\%) & 13 \\
Vertebral hemangioma & 12 (0.2\%) & 11 \\
Rathke cyst & 11 (0.2\%) & 10 \\
Choroid plexus cyst & 6 (0.1\%) & 6 \\
Chiari malformation & 4 (0.1\%) & 4 \\
\bottomrule
\end{tabularx}
\end{center}

\clearpage
\section{Additional illustrations}
\label{sec:additional_cases}
\subsection{Complete report comparison}
Figure~\ref{fig:report_R1} retains all saved words for a post-hoc illustrative glioma/edema case. TP/FP/FN count ontology labels. In this case, MR-World matches both target labels, while the reference's right insular/inferior-parietal location differs from the generated right-frontal description. The generated dimensions and midline shift are absent from the reference. These annotations assess label coverage rather than all clinical facts.
\begin{center}
\includegraphics[width=\textwidth]{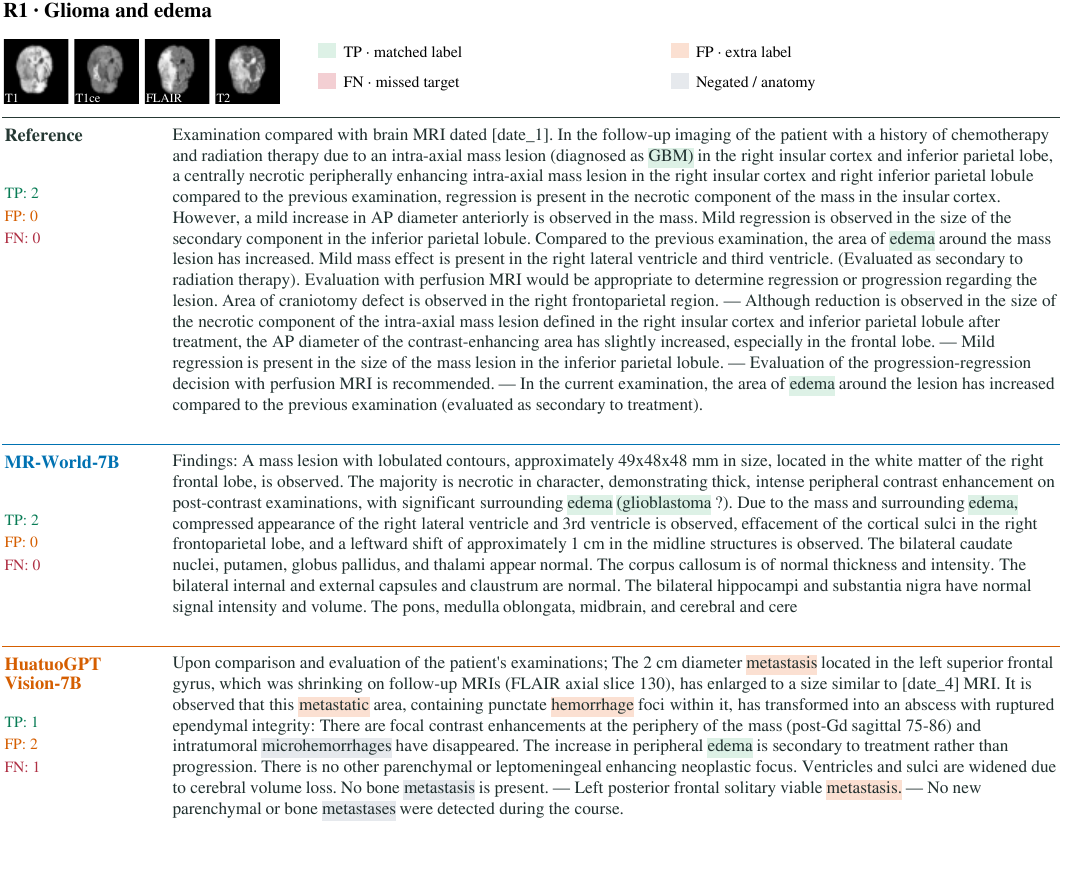}
\captionof{figure}{\textbf{Complete MR-RATE reports with four observed contrasts.} Green: matched target labels; orange: extra labels; gray: negation or anatomy. Original incomplete endings are retained.}
\label{fig:report_R1}
\end{center}

\clearpage
\subsection{Segmentation and evidence response}
Figure~\ref{fig:segmentation_cases} compares the same observed inputs across segmentors. Figure~\ref{fig:belief_cases} shows distinct cases from the separate Bayesian visualization adapter. The cases illustrate spatial behavior; they do not estimate its population frequency.
\noindent\begin{minipage}{\textwidth}
\centering
\includegraphics[width=.84\textwidth]{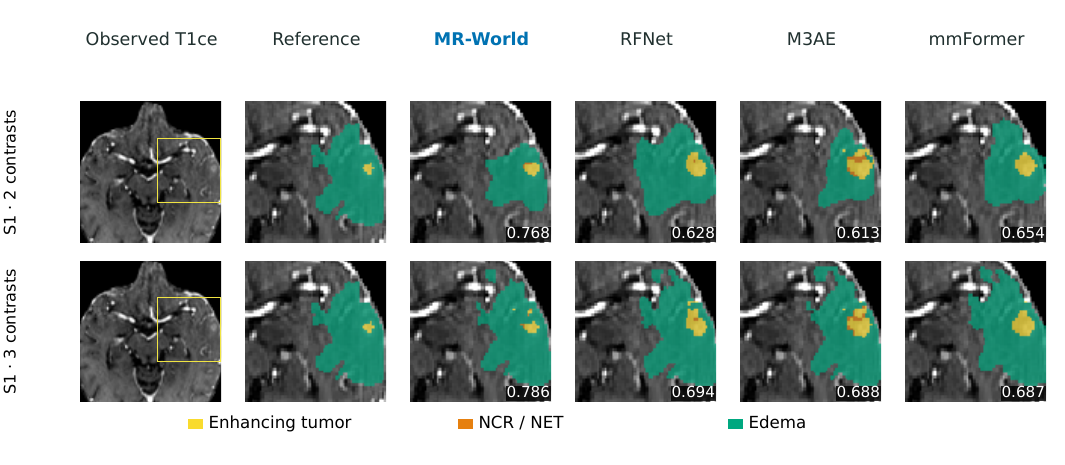}
\captionof{figure}{\textbf{Additional BraTS-GLI segmentation.} T1+T1ce inputs and the same inputs plus FLAIR. Yellow boxes define common reference-covering ROIs. Corner values are saved volume-level ET/WT/TC mean Dice. Enhancing tumor, non-enhancing/necrotic core and edema retain the same colours across methods.}
\label{fig:segmentation_cases}
\end{minipage}
\par\medskip
\noindent\begin{minipage}{\textwidth}
\centering
\includegraphics[width=.84\textwidth]{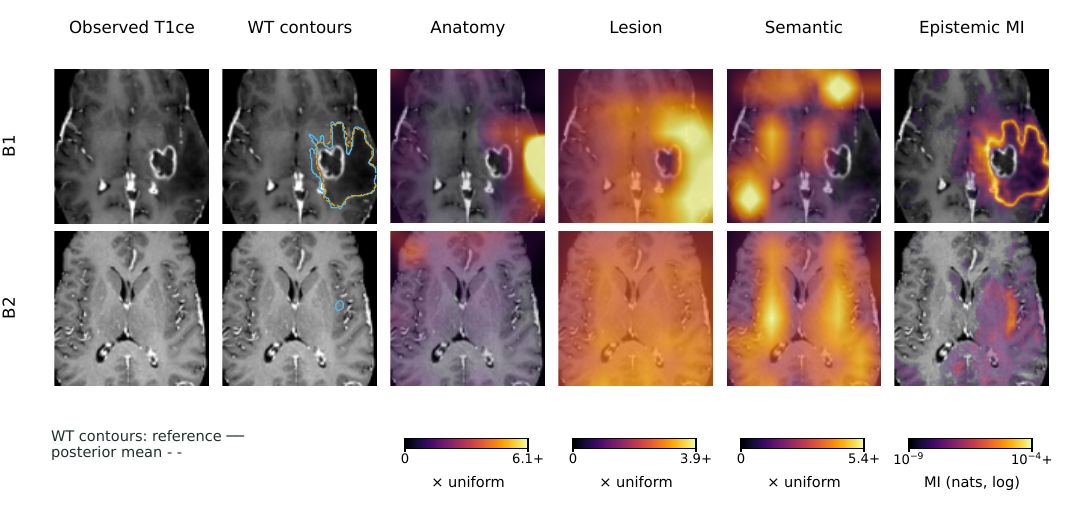}
\captionof{figure}{\textbf{Role attention and posterior uncertainty.} T1+T1ce; central slice 64. WT contours: reference (cyan, solid), posterior mean at $0.5$ (orange, dashed). The three role maps use fixed type-specific ranges; the last column is mutual information from 20 posterior samples.}
\label{fig:belief_cases}
\end{minipage}
\par

\end{document}